\documentclass[twoside]{article}

\usepackage[preprint]{aistats2027}
\usepackage[round]{natbib}

\usepackage{amsmath}
\usepackage{amssymb}
\newcommand{\ent}{\mathbb{H}}      % entropy (operator and component name)
\newcommand{\mi}{\mathbb{I}}       % mutual information
\newcommand{\varname}{\mathbb{V}}  % name of the variance components only, not an operator
\usepackage{mathtools}
\usepackage{amsthm}
\usepackage{tabularx}
\usepackage{booktabs}
\usepackage{caption}
\usepackage{subcaption}
\usepackage{graphicx}
\usepackage{comment}
\usepackage{xcolor}
\usepackage{enumitem}
\usepackage[all]{nowidow}

\usepackage{todonotes}
\AtBeginDocument{%
  \setlength{\marginparsep}{3pt}%
  \setlength{\marginparwidth}{\dimexpr(\paperwidth-\textwidth)/2-\marginparsep-0.12in\relax}%
}
\makeatletter
\newcommand*\iftodonotes{\if@todonotes@disabled\expandafter\@secondoftwo\else\expandafter\@firstoftwo\fi}
\makeatother

\usepackage[colorlinks=true, linkcolor=blue, citecolor=blue, urlcolor=blue]{hyperref}
\usepackage[nameinlink, noabbrev]{cleveref}
\crefname{figure}{Fig.}{Fig.}
\Crefname{figure}{Fig.}{Fig.}
\crefname{subfigure}{Fig.}{Fig.}
\Crefname{subfigure}{Fig.}{Fig.}
\crefname{table}{Table}{Tables}
\Crefname{table}{Table}{Tables}
\crefname{section}{§}{§}
\Crefname{section}{§}{§}
\crefname{subsection}{§}{§}
\Crefname{subsection}{§}{§}
\crefname{appendix}{App.}{App.}
\Crefname{appendix}{App.}{App.}
\crefname{equation}{Eq.}{Eq.}
\Crefname{equation}{Eq.}{Eq.}
\creflabelformat{equation}{#2#1#3}

\begin{document}


\runningauthor{Sindlinger, Grünefeld, Rogers, Frellsen, Hardmeier}

\twocolumn[

\aistatstitle{Separating Ambiguity from Ignorance: \\ Explaining Data Influence by Uncertainty Reduction}

\aistatsauthor{ Johannes Gabriel Sindlinger$^\star$ \And Nils Grünefeld$^\star$ }

\aistatsaddress{ IT University of Copenhagen \\ Pioneer Centre for AI \And IT University of Copenhagen \\ Pioneer Centre for AI }

\aistatsauthor{ Anna Rogers \And Jes Frellsen \And Christian Hardmeier }

\aistatsaddress{ IT University of Copenhagen \\ Pioneer Centre for AI \And Technical University of Denmark \\ Pioneer Centre for AI \And IT University of Copenhagen \\ Pioneer Centre for AI } ]

\begingroup
\renewcommand{\thefootnote}{$\star$}
\footnotetext{Equal contribution; the author order was determined by a coin flip.}
\endgroup

\begin{abstract}
Data attribution quantifies the contribution of individual training examples to a model's predictions.
We approach this problem from the angle of uncertainty reduction: we measure the influence of a training example on a query as the change in predictive uncertainty that its removal causes.
We decompose this change into an epistemic part, reflecting how much the example informs the model about the structure of a problem, and an aleatoric part, reflecting how much it informs the model about ambiguity between alternative answers to a query.
We define the total, aleatoric, and epistemic influences through leave-one-out retraining and derive closed-form Laplace approximations that extend influence functions.
In synthetic problems, a ResNet-9 on CIFAR-10, and a GPT-2 language model trained on Wikipedia, we find that the components carry substantially different signals.
Most notably, we find that for ambiguous queries, the aleatoric and epistemic influences can partially cancel in the total, and the aleatoric component reveals which training examples support the alternative answers underlying the ambiguity.
\end{abstract}

\section{Introduction}

\begin{figure*}[t]
  \centering
  \includegraphics[width=\textwidth]{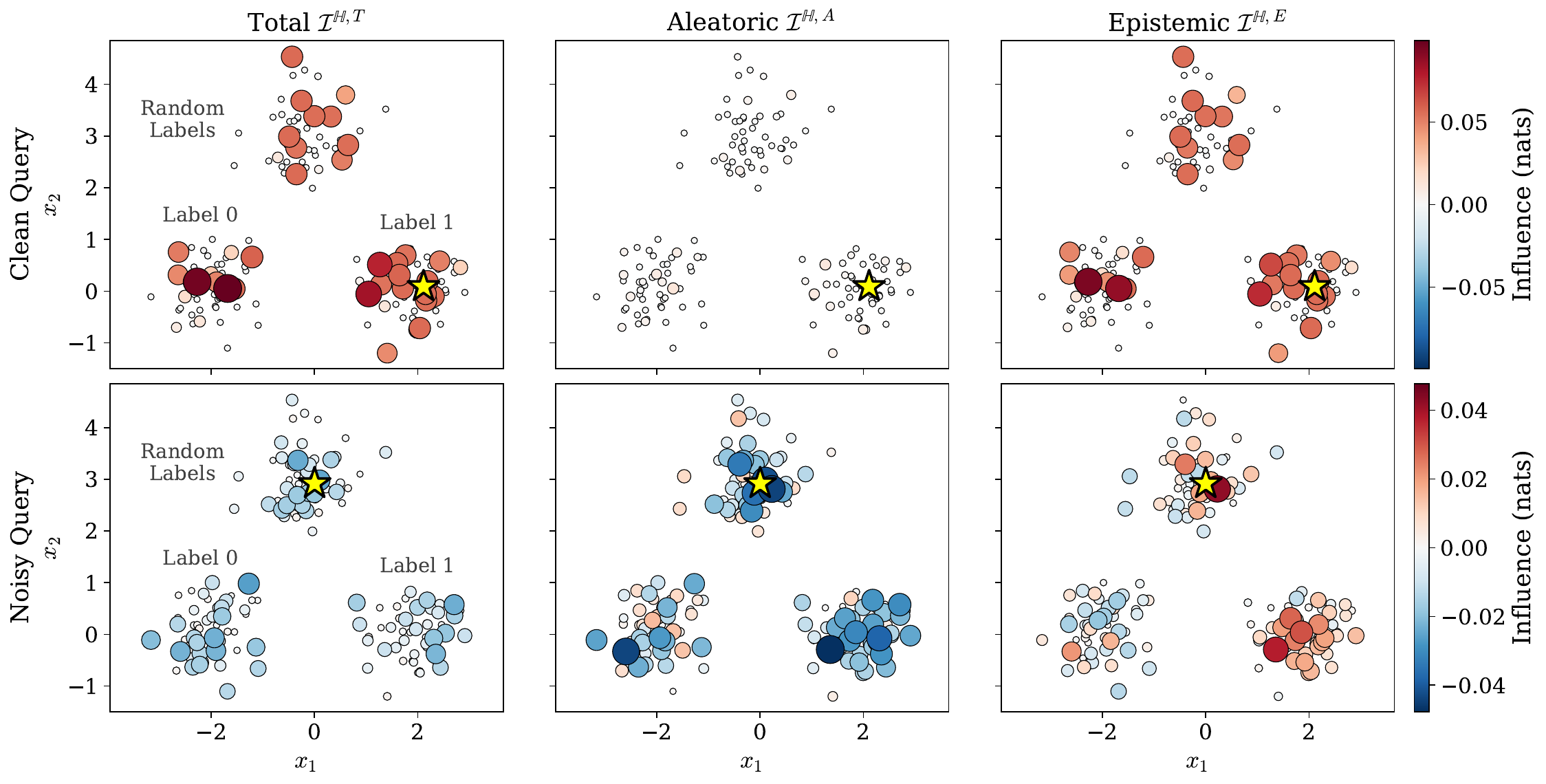}
\caption{
\textbf{Aleatoric and epistemic influences carry substantially different signals, and can cancel in total.}
Exact leave-one-out influence of every training point on the predictive entropy of an MLP for a clean query (top) and a noisy query (bottom; query marked by $\star$).
Color gives the change of the component when the point is removed (red: increase, blue: decrease), marker size its magnitude.}
  \label{fig:mlp-influence-on-query}
\end{figure*}

Which training examples caused a model to make the predictions it does?
This is the problem of data attribution, with applications including model debugging, data curation, and fair compensation of data rights holders \citep{wuehrlHumanCentricFrameworkData2026}.
Influence functions (IFs) \citep{kohUnderstandingBlackboxPredictions2017} have emerged as the most prominent tool for answering this question by estimating the effect of removing a specific training example on the loss of a model's prediction.

For many predictions, however, the change in loss does not capture all relevant aspects of a training example's influence.
Consider the prompt \textit{``A Scandinavian country has its governmental seat in''}, for which a language model may assign substantial probability to Stockholm, Copenhagen, and Oslo alike.
All of these answers may be well supported by the data, because the prompt admits several correct answers.
IFs can identify training examples that support a particular prediction, but when multiple predictions are plausible, they cannot capture which training points move the model toward one answer or another, and to what degree.
This may lead to misleading interpretations in downstream applications, e.g., distorted assignment of credit in creator compensation scenarios.

Uncertainty quantification provides the tools to make this distinction.
Predictive uncertainty is typically decomposed into an \emph{epistemic} part, the extent to which an example informs the model about structural properties of a problem, such as \textit{decision boundaries}, and an \emph{aleatoric} part, reflecting how much the example induces or resolves \textit{ambiguity} between several plausible answers \citep{hullermeierAleatoricEpistemicUncertainty2021, kendallWhatUncertaintiesWe2017a, tyralis-2024-reviewpredictive}.
We turn this decomposition into a data attribution method.
Following the leave-one-out (LOO) principle \citep{cook1977detection}, we measure the influence of a training example on a query as the change in predictive uncertainty that its removal causes, and ask:

\textbf{To what extent does a training example reduce epistemic and aleatoric uncertainty?}

Our contributions are:
\begin{enumerate}[
  leftmargin=2em,
  itemsep=0pt,
  topsep=0pt,
  parsep=4pt,
  before=\vspace{0.2\baselineskip},
  after=\vspace{0.2\baselineskip}
]
    \item[i.] We define the total, aleatoric, and epistemic influence of a training example through exact LOO retraining, for both the entropy and the label-wise variance decomposition.
    To our knowledge, this is the first formulation of data attribution in terms of decomposed predictive uncertainty.
    \item[ii.] We derive closed-form estimates under a Laplace approximation that reuse the curvature approximations of IFs, and show that the classical IF is a rescaling of our total variance influence.
    \item[iii.] On synthetic problems, a ResNet-9 on CIFAR-10, and a GPT-2 language model trained on Wikipedia, we show that the aleatoric and epistemic influences capture different signals and differ most for ambiguous queries, where they can partially cancel each other in the total (\cref{fig:mlp-influence-on-query}).
    The aleatoric influence identifies training data that shift the balance between competing answers to the given query, whereas the epistemic influence surfaces data on the structure of the problem as a whole.
    Classical IFs only distinguish data for and against the predicted answer.
\end{enumerate}

\section{Preliminaries}
\label{sec:preliminaries}

\paragraph{Notation.}
We consider a supervised learning setup with dataset $\mathcal{D} = \{z_i\}_{i=1}^n = \{(x_i, y_i)\}_{i=1}^n$ and a model with parameters $\theta \in \mathbb{R}^d$, trained by minimizing the empirical risk $\mathcal{R}(\theta)=\sum_{i=1}^n \ell(\theta,z_i)$ with per-example loss $\ell$.
We write $\widehat\theta = \arg\min_\theta \mathcal{R}(\theta)$ for the trained parameters, $z_j\in\mathcal D$ for a training point whose removal we study, and $\mathcal D_{-j}=\mathcal D\setminus\{z_j\}$ for the corresponding reduced training set.
Attribution scores are evaluated for a \emph{query} $x'$, whose target is the random variable $Y'$ over $K$ classes, indexed by $c\in\{1,\dots,K\}$. 
We write $\widehat c := \arg\max_c p(Y'=c\mid x',\widehat\theta)$ for the predicted class for the query.

Throughout the derivations we assume $\mathcal R$ to be twice differentiable and its Hessian
$H := \nabla_\theta^2 \mathcal R(\widehat\theta)$ at the fitted solution to be positive definite.\footnote{This is an idealistic assumption that usually does not hold for neural networks \citep{sagunEmpiricalAnalysisHessian2018}.
Classical IFs rest on it as well and remain meaningful in practice \citep{baeIfInfluenceFunctions2022a}.
Our estimators follow the same logic (\cref{app:convexity}).}

\subsection{Classical Leave-One-Out Attribution and Influence Functions}
\label{sec:classical-if}
A natural way to approach data attribution is the \textit{leave-one-out} (LOO) principle \citep{cook1977detection}: how does an observable $\phi(\widehat\theta)$ of the trained parameters change when a single training point $z_j$ is removed from $\mathcal D$ and the model is retrained from scratch?
Formally,
\begin{equation}
    \mathcal I(z_j;\phi)
    = \phi(\widehat\theta_{-j}) - \phi(\widehat\theta),
    \label{eq:loo-observable}
\end{equation}
where $\widehat\theta_{-j}=\arg\min_\theta\{\mathcal{R}(\theta)-\ell(\theta,z_j)\}$ is the minimizer on $\mathcal D_{-j}$.
Evaluating \cref{eq:loo-observable} exactly requires retraining for every $z_j$.

\paragraph{Influence functions.}
IFs approximate the LOO effect by a first-order Taylor expansion \citep{kohUnderstandingBlackboxPredictions2017}.
Rather than retraining, they treat the loss of $z_j$ as weighted by $1+\epsilon$ in the empirical risk, so that $\epsilon$ scales its contribution,
\begin{equation}
    \widehat\theta_{\epsilon,j}
    := \arg\min_\theta\{\mathcal{R}(\theta)+\epsilon\,\ell(\theta,z_j)\},
    \label{eq:loo_risk}
\end{equation}
which recovers $\widehat\theta$ at $\epsilon=0$ and $\widehat\theta_{-j}$ at $\epsilon=-1$.
Assuming $\phi$ is differentiable, its first-order sensitivity in $\epsilon$ evaluated at $\epsilon=0$ is
\begin{equation}
    \frac{d\,\phi(\widehat\theta_{\epsilon,j})}{d\epsilon}\Big|_{\epsilon=0}
    = -\nabla_\theta\phi(\widehat\theta)^\top H^{-1}g_j,
    \label{eq:influence-up}
\end{equation}
with per-example gradient $g_j:=\nabla_\theta\ell(\widehat\theta,z_j)$ and Hessian $H:=\nabla^2_\theta \mathcal{R}(\widehat\theta)$ of the empirical risk at $\widehat\theta$ \citep{kohUnderstandingBlackboxPredictions2017}.
The Taylor expansion of $\phi(\widehat\theta_{\epsilon,j})$ around $\epsilon=0$, evaluated at full removal ($\epsilon=-1$), yields the non-retraining estimate
\begin{equation}
    \widetilde{\mathcal I}(z_j;\phi)
    = \nabla_\theta\phi(\widehat\theta)^\top H^{-1}g_j
    \label{eq:loo-influence}
\end{equation}
Choosing the loss of the query as observable yields the original formulation of \citet{kohUnderstandingBlackboxPredictions2017}, which asks \textit{how the loss of the query changes when a training point is removed}.
We call the resulting estimate $\widetilde{\mathcal I}^{\ell}$ the \emph{loss influence}.
Throughout, $\mathcal I$ denotes an exact LOO influence and $\widetilde{\mathcal I}$ its non-retraining approximation.

The main computational obstacle in \cref{eq:loo-influence} is the inverse Hessian, which is intractable to compute at scale and is replaced in practice by tractable curvature approximations \citep[e.g.][]{martensOptimizingNeuralNetworks2015, georgeFastApproximateNatural2018, changScalableInfluenceFact2024, NEURIPS2020_e6385d39}.
Our derivations are agnostic to this choice.%

\subsection{Predictive Uncertainty and Its Decomposition}
\label{sec:uncertainty-decomp}
The Bayesian framework quantifies uncertainty with a posterior distribution $p(\theta\mid\mathcal D)$ over the parameters, replacing the single point estimate of standard training.
In practice, few models are learned this way.
Minimizing a regularized objective, however, corresponds to maximum-a-posteriori (MAP) estimation \citep{PatternRecognitionMachine, goodfellowDeepLearning2016}, so the minimizer $\widehat\theta$ is exactly the posterior mode.

Predictive uncertainty is the uncertainty about the target $Y'$ for the query $x'$.
It is commonly split into two parts \citep{hullermeierAleatoricEpistemicUncertainty2021}: an \textit{aleatoric} ($A$) part that captures the irreducible noise in the data, and an \textit{epistemic} ($E$) part that stems from limited knowledge of the parameters given finite data.
Writing $U^\bullet_{x'}$, $\bullet\in\{T,A,E\}$, for a total, aleatoric, or epistemic uncertainty measure at $x'$, the split takes the additive form $U^T_{x'}(\mathcal D) = U^A_{x'}(\mathcal D) + U^E_{x'}(\mathcal D)$.
Below, we instantiate $U$ from two perspectives, as the predictive entropy ($\ent$) of the whole distribution and as the label-wise variance ($\varname$) of a single class.

\paragraph{Entropy decomposition.}
A widely used information-theoretic decomposition operates at the level of the full predictive distribution, decomposing its entropy into an aleatoric and an epistemic component \citep{smithUnderstandingMeasuresUncertainty2018},
\begin{equation}
\begin{aligned}
    \underbrace{\ent[Y'\mid x',\mathcal D]}_{\ent^T_{x'}(\mathcal D)}
    =\ &\underbrace{\mathbb E_{\Theta\mid\mathcal D}\!\left[\ent[Y'\mid x',\Theta]\right]}_{\ent^A_{x'}(\mathcal D)} \\
    &+ \underbrace{\mi[Y';\Theta\mid x',\mathcal D]}_{\ent^E_{x'}(\mathcal D)}.
\end{aligned}
    \label{eq:entropy-decomp}
\end{equation}
The aleatoric term is the conditional entropy of $Y'$ given the parameters, averaged over the posterior $\Theta\sim p(\theta\mid\mathcal D)$; the epistemic term is the mutual information between $Y'$ and $\Theta$.

\paragraph{Label-wise variance decomposition.}
A second decomposition operates at the level of individual labels, using variance to quantify uncertainty about a single class, in a binary contrast against all other classes combined \citep{saleSecondOrderUncertaintyQuantification2023, saleLabelwiseAleatoricEpistemic2024}.
For a class $c$, the indicator $Y'_c$ of the target taking value $c$ is Bernoulli with success probability $p_c(\theta):=p(Y'=c\mid x',\theta)$, and decomposing its variance over the posterior with the law of total variance yields
\begin{equation}
\begin{aligned}
    \underbrace{\mathrm{Var}(Y'_c\mid x',\mathcal D)}_{\varname^T_{x',c}(\mathcal D)}
    =\ &\underbrace{\mathbb E_{\Theta\mid\mathcal D}\!\left[p_c(\Theta)\big(1-p_c(\Theta)\big)\right]}_{\varname^A_{x',c}(\mathcal D)} \\
    &+ \underbrace{\mathrm{Var}_{\Theta\mid\mathcal D}\!\left[p_c(\Theta)\right]}_{\varname^E_{x',c}(\mathcal D)}.
\end{aligned}
    \label{eq:variance-decomp}
\end{equation}

Evaluating the splits in \cref{eq:entropy-decomp,eq:variance-decomp} requires the posterior $p(\theta\mid\mathcal D)$, which is intractable for neural networks and is approximated in practice, e.g., by variational inference \citep{blundellWeightUncertaintyNeural2015}, deep ensembles \citep{lakshminarayananSimpleScalablePredictive2017}, or the Laplace approximation \citep{mackayPracticalBayesianFramework1992}.
Our approximations build on the latter, which fits a Gaussian at the mode, $q(\theta\mid\mathcal D)=\mathcal N(\widehat\theta,\,H^{-1})$, as its covariance is the inverse of the same Hessian $H$ that the IF of \cref{sec:classical-if} inverts.%

\section{Data Attribution by Uncertainty Reduction}
\label{sec:uncertainty-attribution}
We now introduce uncertainty reduction as a data attribution method.
For a query $x'$ and a training point $z_j$, we ask for the \textbf{change of predictive uncertainty at $x'$ when $z_j$ is removed}.
We first define this change exactly and then derive a closed-form approximation of it in the IF regime of \cref{sec:classical-if}.

\subsection{Exact Uncertainty Influences}
\label{sec:exact-influences}
For each uncertainty measure $U\in\{\ent,\varname\}$ of \cref{sec:uncertainty-decomp}, the total, aleatoric, and epistemic influence of $z_j$ on $x'$ is the LOO change of the respective component (\cref{eq:loo-observable}),
\begin{equation}
    \mathcal I_{j\to x'}^{U,\bullet}
    :=
    U_{x'}^\bullet(\mathcal D_{-j})
    -
    U_{x'}^\bullet(\mathcal D),
    \qquad \bullet\in\{T,A,E\}.
    \label{eq:uncertainty-loo}
\end{equation}
A positive influence means that removing $z_j$ increases the uncertainty, so $z_j$ reduces it while present.
Additivity of the decompositions immediately gives
\begin{equation}
    \mathcal I^{U,T}_{j\to x'} = \mathcal I^{U,A}_{j\to x'} + \mathcal I^{U,E}_{j\to x'}.
    \label{eq:influence-additivity}
\end{equation}
For the label-wise variance, the influence is class-specific, and we write $\mathcal I^{\varname,\bullet}_{j\to(x',c)}$ for the influence on the variance of class $c$.

\subsection{Non-Retraining Approximation}
\label{sec:approximation}
Evaluating \cref{eq:uncertainty-loo} requires one retraining per training point, which is infeasible at scale.
We therefore derive a closed-form approximation from the Laplace posterior of \cref{sec:uncertainty-decomp}, reweighting $z_j$ as for IFs (\cref{eq:loo_risk}).
\cref{app:uncertainty-derivations} gives the full derivation.
Classical IFs and the Laplace approximation rely on the same local quadratic approximation of the training objective around $\widehat\theta$: IFs use it to approximate the response of the fitted parameters, while Laplace additionally interprets $H^{-1}$ as the local posterior covariance.
Since the split into aleatoric and epistemic uncertainty depends on both, \textbf{we derive how both the mode and the covariance change when a training point is reweighted}.

\paragraph{Posterior response.}
\looseness=-1 Reweighting $z_j$ as in \cref{eq:loo_risk} moves the mode to $\widehat\theta_{\epsilon,j}$ and changes the curvature to $H_{\epsilon,j} := H + \epsilon H_j$. %
Here, $H_j := \nabla^2_\theta \ell(\widehat\theta, z_j)$ is the Hessian of the loss at $z_j$.
The Laplace posterior of the upweighted objective is thus $q_{\epsilon,j}(\theta) = \mathcal N(\widehat\theta_{\epsilon,j},\, H_{\epsilon,j}^{-1})$, and its mode and covariance respond to the upweighting as
\begin{equation}
    \frac{d\widehat\theta_{\epsilon,j}}{d\epsilon}\bigg|_{\epsilon=0} = -H^{-1} g_j,
    \qquad
    \frac{d H_{\epsilon,j}^{-1}}{d\epsilon}\bigg|_{\epsilon=0} = -H^{-1} H_j H^{-1}.
    \label{eq:posterior-responses}
\end{equation}
The first is the parameter response behind the classical IF (\cref{eq:influence-up}), the second its counterpart for the covariance.

\paragraph{Predictive response.}
Both responses influence the uncertainty components through the predictive distribution for the query.
We use the linearized Laplace approximation \citep{immerImprovingPredictionsBayesian2021}, which treats the logits of the query as linear in the parameters.
For class $c$, let
\begin{equation}
\begin{aligned}
    \widehat p_c(\epsilon) &:= p(Y'=c\mid x',\widehat\theta_{\epsilon,j}),
    \\
    a_c(\epsilon) &:= \nabla_\theta p(Y'=c\mid x',\widehat\theta_{\epsilon,j})
\end{aligned}
\label{eq:query-class-probability}
\end{equation}
be the class probability at the upweighted mode and its gradient there, with $\widehat p_c := \widehat p_c(0)$ and $a_c := a_c(0)$ at the full-data parameters.
A first-order expansion of the class probability around the perturbed mode, i.e., the delta method \citep{doobLimitingDistributionsCertain1935}, then gives it the posterior mean $\widehat p_c(\epsilon)$ and the posterior variance
\begin{equation}
    v_{x',c}(\epsilon) := a_c(\epsilon)^\top H_{\epsilon,j}^{-1}a_c(\epsilon),
    \qquad
    v_{x',c} := v_{x',c}(0).
    \label{eq:predictive-variance}
\end{equation}
Under our local approximations (\cref{eq:local-components}), the uncertainty components depend on the upweighting only through these two moments.
The shift of the mode changes both of them, the variance through the gradient $a_c(\epsilon)$, whereas the change of the covariance affects only the variance.
With \cref{eq:posterior-responses}, this gives
\begin{equation}
\begin{aligned}
    \frac{d\widehat p_c(\epsilon)}{d\epsilon}\bigg|_{\epsilon=0} &= -s_{j\to(x',c)},
    \\
    \frac{dv_{x',c}(\epsilon)}{d\epsilon}\bigg|_{\epsilon=0} &= -\bigl(r_{j\to(x',c)} + m_{j\to(x',c)}\bigr),
\end{aligned}
    \label{eq:predictive-responses}
\end{equation}
with
\begin{equation}
\begin{aligned}
    s_{j\to(x',c)} &:= a_c^\top H^{-1}g_j,
    \\
    r_{j\to(x',c)} &:= a_c^\top H^{-1}H_jH^{-1}a_c,
    \\
    m_{j\to(x',c)} &:= 2\,a_c^\top H^{-1}B_cH^{-1}g_j,
\end{aligned}
    \label{eq:uncertainty-interactions}
\end{equation}
where $B_c := \nabla^2_\theta\, p(Y'=c\mid x',\widehat\theta)$ is the Hessian of the query's class probability, evaluated with the linearized logits.
The probability shift $s_{j\to(x',c)}$ is the classical influence on the class probability, i.e., \cref{eq:loo-influence} with $\phi = p_c$.
The covariance shift $r_{j\to(x',c)}$ and the mode shift $m_{j\to(x',c)}$ are the two parts of the response of its posterior variance, caused by the change of the covariance and by the shift of the mode.
The mode shift is again a classical influence, \cref{eq:loo-influence} with the variance at fixed covariance, $\phi(\theta) = \nabla_\theta p_c(\theta)^\top H^{-1}\nabla_\theta p_c(\theta)$, as the observable.

\paragraph{Uncertainty influences.}
In terms of the posterior mean and variance of the class probabilities, the local approximations of the total and epistemic uncertainties are
\begin{equation}
\begin{aligned}
    \varname^T_{x',c}(\epsilon)
    &\approx
    \widehat p_c(\epsilon)\bigl(1-\widehat p_c(\epsilon)\bigr),
    \qquad
    \varname^E_{x',c}(\epsilon)
    \approx
    v_{x',c}(\epsilon),
    \\
    \ent^T_{x'}(\epsilon)
    &\approx
    -\sum_{c=1}^{K} \widehat p_c(\epsilon)\log\widehat p_c(\epsilon),
    \\
    \ent^E_{x'}(\epsilon)
    &\approx
    \frac12\sum_{c=1}^{K} \frac{v_{x',c}(\epsilon)}{\widehat p_c(\epsilon)}.
\end{aligned}
\label{eq:local-components}
\end{equation}
The aleatoric component is the difference between the total and the epistemic component in either decomposition.
A Taylor expansion of \cref{eq:local-components} around $\epsilon=0$ with \cref{eq:predictive-responses}, evaluated at full removal ($\epsilon=-1$), yields the label-wise variance influences
\begin{equation}
\begin{aligned}
    \widetilde{\mathcal I}^{\varname,T}_{j\to(x',c)}
    &=
    (1-2\widehat p_c)\,
    s_{j\to(x',c)},
    \\
    \widetilde{\mathcal I}^{\varname,E}_{j\to(x',c)}
    &=
    r_{j\to(x',c)} + m_{j\to(x',c)},
\end{aligned}
    \label{eq:hessian-loo-summary}
\end{equation}and the entropy influences
\begin{equation}
\begin{aligned}
    \widetilde{\mathcal I}^{\ent,T}_{j\to x'}
    &=
    -\sum_{c=1}^{K}
    \log\widehat p_c\,
    s_{j\to(x',c)},
    \\
    \widetilde{\mathcal I}^{\ent,E}_{j\to x'}
    &=
    \frac12
    \sum_{c=1}^{K}
    \left(
    \frac{r_{j\to(x',c)}}{\widehat p_c}
    +
    \frac{v_{x',c}\, s_{j\to(x',c)}}{\widehat p_c^{\,2}}
    \right).
\end{aligned}
\label{eq:entropy-hessian-loo-summary}
\end{equation}
In both cases the aleatoric influence is the difference between the total and the epistemic influence.
The estimators reuse the curvature computations of standard IFs.
Their complexity is discussed in \cref{app:complexity}.

\newenvironment{tightquote}
  {\vspace{-0\baselineskip}
   \begin{quote}
   \setlength{\parskip}{0pt}
   \itshape}
  {\end{quote}
   \vspace{-0.7\baselineskip}}

\section{Experiments}
\label{sec:experiments}
\begin{figure}[t]
  \centering
  \includegraphics[width=\linewidth]{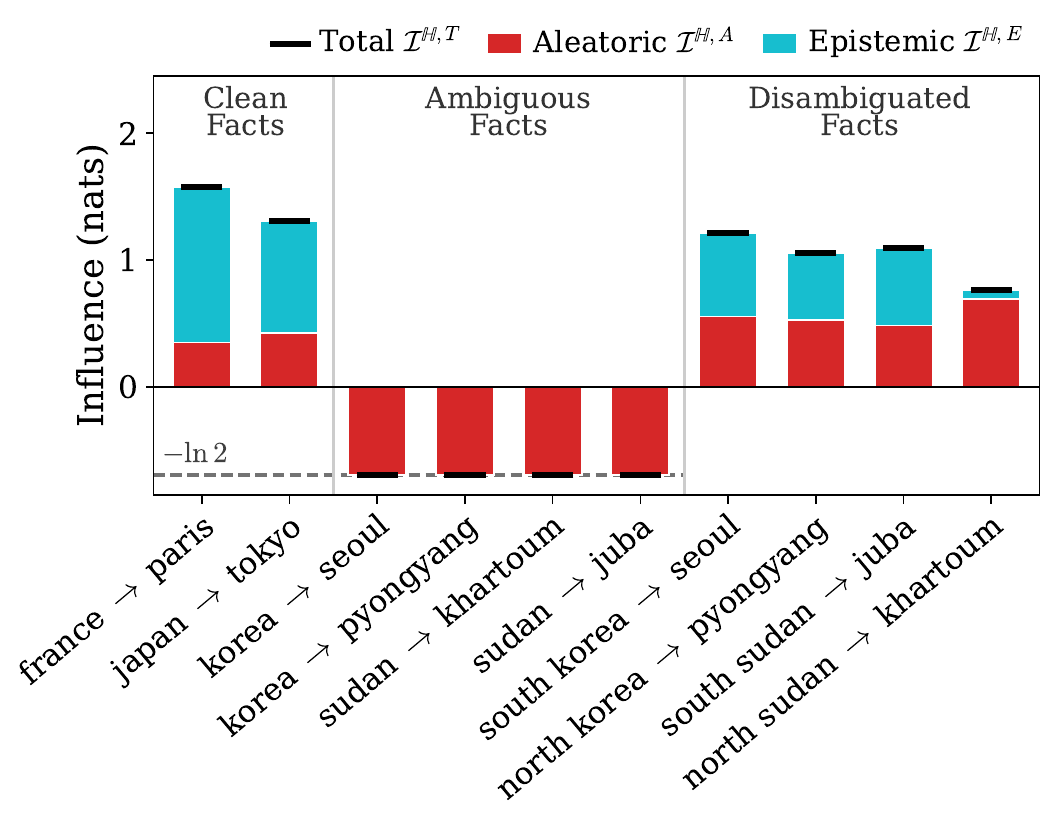}
\caption{Exact LOO entropy influences in the language example.
Each bar shows how removing a fact changes the entropy of the prediction for that same fact.}
\label{fig:lm-attribution}
\end{figure}

We study the decomposed influences over a broad spectrum, from exactly retrainable to real-world settings.
First, a small, illustrative language example motivates the decomposition (\cref{sec:exp-lm}).
Then, on synthetic problems, we test whether the aleatoric and epistemic influences carry different signals (\cref{sec:exp-exact}) and how our approximations relate to them and the loss influence (\cref{sec:exp-hessian}).
Finally, we ask which training data the approximations surface at realistic scale (\cref{sec:exp-realistic}).

Since we aim to explain a prediction rather than an error, we evaluate the label-wise variance influences and the loss influence at the predicted class $\widehat c$, held fixed across removals.
Experimental details are given in \cref{app:exp-details}.

\subsection{Illustrative Language Example}
\label{sec:exp-lm}

We train a deep ensemble of single-layer transformers on ten facts of the form ``\texttt{capital of [X] is [Y]}'' falling into three categories: \textit{clean} facts with a single answer (\texttt{france} $\to$ \texttt{paris}), \textit{ambiguous} facts, whose entity occurs with two answers (\texttt{korea} $\to$ \texttt{seoul} and \texttt{korea} $\to$ \texttt{pyongyang}), and \textit{disambiguated} facts that assign each of these answers to a more specific entity (\texttt{south korea} $\to$ \texttt{seoul}, \texttt{north korea} $\to$ \texttt{pyongyang}).
For each fact, we retrain the ensemble without it and evaluate the exact entropy influences on the removed fact itself (\cref{fig:lm-attribution}).

\looseness=-1 We find that in this toy setting removing one fact of an ambiguous pair lowers the aleatoric entropy by $\ln 2$, i.e., the entropy of two equally likely answers, as the predictive distribution collapses onto the remaining answer.
Removing a clean fact raises primarily the epistemic entropy, and removing a disambiguating fact raises both.
The components of uncertainty thus separate the facts that define an ambiguity from those that carry knowledge; the total influence alone does not.

\subsection{Do the aleatoric and epistemic influences carry different signals?}
\label{sec:exp-exact}
\begin{tightquote}
Yes, most clearly for ambiguous queries, where the aleatoric and epistemic influence components can partially cancel in the total.
\end{tightquote}
\begin{figure}[t]
  \centering
  \includegraphics[scale=0.4545]{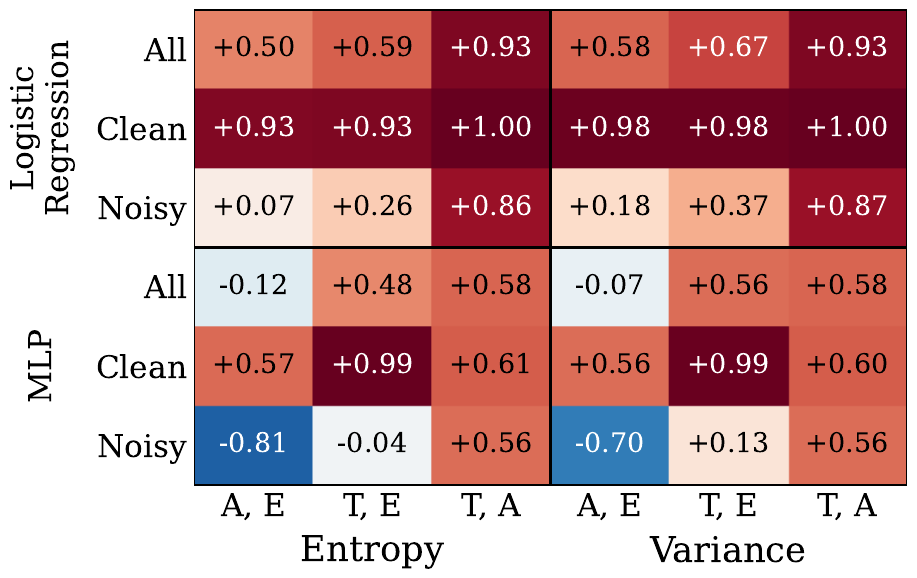}
\caption{Mean per-query Spearman correlation between pairs of exact influence components.}
  \label{fig:exact-structure}
\end{figure}

We train logistic regressions and small MLPs with variational inference on a binary problem with two clean clusters, one noisy cluster, and queries from both (\cref{fig:toy-data}).
\Cref{fig:exact-structure} reports the Spearman correlation between aleatoric, epistemic, and total influence components, averaged over the clean, noisy, and all queries.

For clean queries, the total follows the epistemic component in both models, as there is little ambiguity to resolve.
For noisy queries, the aleatoric and epistemic components diverge: they are only weakly correlated in the logistic regression and anti-correlated in the MLP ($\rho = -0.81$ for entropy, $-0.70$ for variance).
With opposite signs, they partially cancel in the total, so a training point that trades aleatoric against epistemic uncertainty can appear unimportant (\cref{fig:mlp-influence-on-query}).

These findings hold regardless of whether uncertainty is measured by entropy or by variance.
In the binary problem, the two decompositions nearly coincide: each component correlates with its counterpart in the other measure at $\rho \geq 0.95$ (\cref{fig:measure-agreement}).
This agreement is a consequence of the binary problem setting.
With two classes, any probability mass the predicted class loses goes to the other class, so the entropy behaves much like the variance of the predicted class.
With more classes, probability mass can also shift among the competing classes, which changes the entropy but not the variance at the predicted class.

\looseness=-1 We therefore repeated the experiment with three classes.
In this setting, we find that for the clean queries, one label dominates and the problem is effectively binary again.
Accordingly, the two decompositions align for clean queries, but the alignment drops for noisy ones.
Full supplementary results for three classes are available in \cref{app:three-class}. %

\subsection{How do the approximations relate to the exact influences and to the loss influence?}
\label{sec:exp-hessian}

\begin{tightquote}
The approximations preserve the aleatoric--epistemic divergence for noisy queries, and the loss influence is a rescaling of the total variance influence.
\end{tightquote}

\begin{figure}[t]
  \centering
  \begin{subfigure}[t]{0.677\linewidth}
    \centering
    \includegraphics[scale=0.4545]{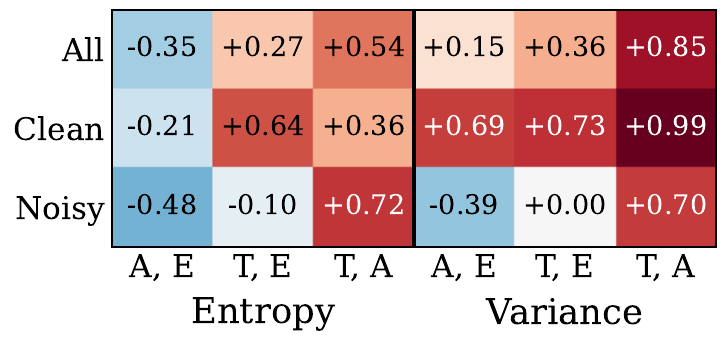}
    \caption{Between approximated components.\vphantom{$\widetilde{\mathcal I}^{\ell}$}}
    \label{fig:mlp-approx-structure}
  \end{subfigure}\hfill
  \begin{subfigure}[t]{0.299\linewidth}
    \centering
    \includegraphics[scale=0.4545]{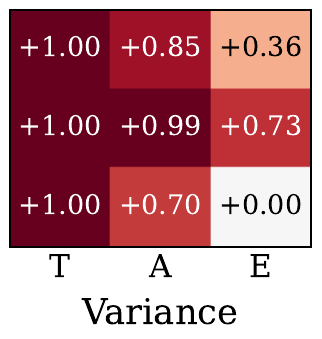}
    \caption{With $\widetilde{\mathcal I}^{\ell}$.}
    \label{fig:mlp-approx-kl}
  \end{subfigure}
\caption{Mean per-query Spearman correlation of the Laplace-approximated influences in the MLP.}
  \label{fig:mlp-approx}
\end{figure}
We compute the approximations (\cref{eq:entropy-hessian-loo-summary,eq:hessian-loo-summary}) for the MLP of \cref{sec:exp-exact} (\cref{fig:mlp-approx-structure}).
The main finding of the exact influences persists: for noisy queries, the aleatoric and epistemic components are anti-correlated, under entropy ($\rho = -0.48$) and variance ($\rho = -0.39$).
In contrast to the exact influences, the total variance influence now follows the aleatoric component throughout ($\rho \geq 0.70$), including for clean queries.

\paragraph{Relation to the loss influence.}
We compare the loss influence with the variance influences, since both are label-wise, i.e., evaluated at a single class, and arithmetically close.
$\widetilde{\mathcal I}^{\ell}$ ranks the training points exactly like the total influence for every query (\cref{fig:mlp-approx-kl}, $\rho = 1.00$ in all groups).
This is not coincidental, as both are multiples of the probability shift: $\widetilde{\mathcal I}^{\varname,T}_{j\to(x',\widehat c)} = (1 - 2\widehat p_{\widehat c})\, s_{j\to(x',\widehat c)}$ by \cref{eq:hessian-loo-summary}, and $\widetilde{\mathcal I}^{\ell}_{j\to(x',\widehat c)} = -s_{j\to(x',\widehat c)}/\widehat p_{\widehat c}$.\footnote{For any class $c$, the gradient of the query loss $-\log p(Y' = c \mid x', \theta)$ at $\widehat\theta$ is $-a_c/\widehat p_c$, so \cref{eq:loo-influence} gives $-a_c^\top H^{-1} g_j / \widehat p_c = -s_{j\to(x',c)}/\widehat p_c$.}
\looseness=-1 Since $1 - 2\widehat p_{\widehat c}$ changes sign at $\widehat p_{\widehat c} = 0.5$, the two rankings agree exactly within a query when the predicted class holds more than half of the probability, and are exactly reversed otherwise.
In binary problems, the predicted class always holds at least half, which is why the two coincide here; in our three-class problem, the same relation holds under exact retraining (\cref{app:three-class}).

The aleatoric influence coincides with $\widetilde{\mathcal I}^{\ell}$ only for clean queries ($\rho = 0.70$ for noisy ones), and the epistemic influence is related to it for clean queries ($\rho = 0.73$) but not for noisy ones ($\rho = 0.00$).

\paragraph{Validity of the estimators.}
Our estimators inherit the validity of the loss influence, as they build on the same gradient--Hessian products.
Where the loss influence correlates closely with the exact LOO change, as in the logistic regression, our estimators correlate closely with their exact counterparts as well, and where it does not, as in the MLP, neither do they (\cref{app:approx-accuracy}).
This is the known deviation of IFs from LOO retraining in deep, non-convex models \citep{basu-2020-influencefunctions, baeIfInfluenceFunctions2022a}, where the effect of removing a single point is easily dominated by retraining noise.
We therefore also evaluate the estimators with the linear datamodeling score \citep[LDS;][]{parkTRAKAttributingModel2023a}, which retrains on random subsets instead.
For the noisy queries of the MLP, the aleatoric influences reach an LDS of $0.52$ under both measures and the epistemic influences reach $0.21$ (entropy) and $0.43$ (variance), against $0.58$ for the loss influence on the query loss.\footnote{On clean queries, all methods are near zero ($|\mathrm{LDS}| \le 0.11$), which is expected as these predictions are saturated and barely change even when subsets are removed.}
Notably, our estimators thus perform on par with or above other data attribution methods such as TRAK (\citealp{parkTRAKAttributingModel2023a}; \cref{app:approx-accuracy}).

Moreover, even where the estimators deviate from exact retraining, they decompose an influence that is commonly used: the loss influence is a rescaling of our total variance influence estimator, and the aleatoric and epistemic estimators relate to each other much like their exact counterparts (\cref{fig:exact-structure,fig:mlp-approx-structure}).

We therefore view the fidelity of our estimators like that of the Laplace approximation they build on, which need not be faithful to the true posterior, but whose uncertainties are widely used \citep{mackayPracticalBayesianFramework1992, daxbergerLaplaceRedux2021, immerImprovingPredictionsBayesian2021}.
The same holds for IFs: they deviate from LOO retraining, but yield meaningful attributions in practice \citep{grosseStudyingLargeLanguage2023, changScalableInfluenceFact2024, ruisProceduralKnowledgePretraining2025, sindlinger2026undertheinfluence}. As our estimators inherit the validity of the loss influence, we expect them to yield meaningful attributions as well.

\subsection{What training data do they surface in realistic models?}
\label{sec:exp-realistic}

\begin{tightquote}
For clean queries, all influences surface data that exemplify the predicted answer.
For noisy queries, the loss influence only distinguishes data for and against the prediction, whereas the uncertainty influences also surface the competing answers and the overall structure of a problem.
\end{tightquote}

\begin{figure}[t]
  \centering
  \includegraphics[width=\linewidth]{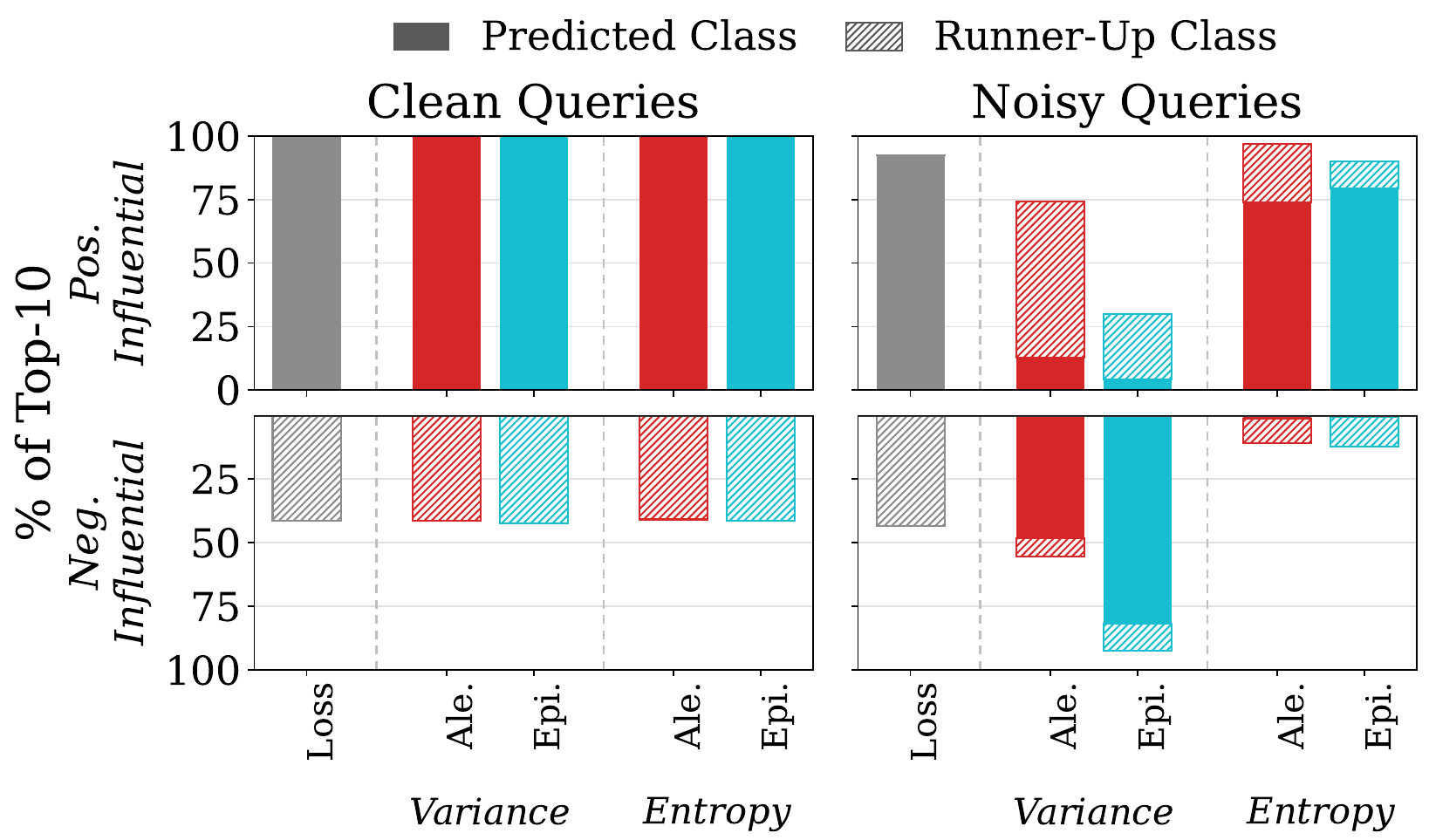}
\caption{Most influential training images on CIFAR-10.
Each bar shows the share of the ten most positively and negatively influential training images that carry the query's predicted class or its runner-up class.}
\label{fig:cifar-retrieval}
\end{figure}

\looseness=-1 We apply the approximations to an image classifier on CIFAR-10, a dataset known for considerable ambiguity \citep{petersonHumanUncertaintyMakes2019}, and to a GPT-2 language model, which scales up the experiment of \cref{sec:exp-lm} to large language model size.
In both, we call a query \textit{noisy} if its predicted class holds less than half of the probability.
As \textit{clean} queries, we select an equal number of samples with the highest predicted-class probability.
By \cref{sec:exp-hessian}, the total variance influence then ranks the training data exactly as the loss influence for every clean query and exactly reversed for every noisy one.
We thus omit the total influences and discuss the aleatoric, epistemic, and loss influences.

\paragraph{CIFAR-10.}
\label{sec:exp-cifar}
\looseness=-1 We train a ResNet-9 \citep{heDeepResidualLearning2016} on CIFAR-10~\citep{krizhevskyLearningMultipleLayers2009} and use an EK-FAC approximation of the Hessian~\citep{martensOptimizingNeuralNetworks2015, georgeFastApproximateNatural2018}, with $n=187$ noisy queries.
We find that for the clean queries, all influences surface the same images, almost all of the predicted class (\cref{fig:cifar-retrieval}).
For noisy queries, their signals diverge: the positively influential images under $\widetilde{\mathcal I}^{\ell}$ still share the class of the prediction ($92\%$), the entropy influences surface a mixture of the predicted and the runner-up class, and the variance influences surface the alternatives, with images of the prediction among their negatively influential ones.
The correlations between the components are reported in \cref{app:realistic-correlations}.

The divergence between the entropy and variance influences is a consequence of how the two measures respond to shifts of probability mass.
With several plausible classes, any mass that moves from the unlikely classes to one of the plausible ones lowers the entropy, so images of each plausible class reduce it, to different degrees, and appear mixed among the most influential ones.
The variance at the predicted class instead separates the prediction from its alternatives: as the prediction holds less than half of the probability for noisy queries, images of the prediction raise it, whereas images of the alternatives lower it.

\begin{figure}[t]
  \centering
  \includegraphics[width=\linewidth]{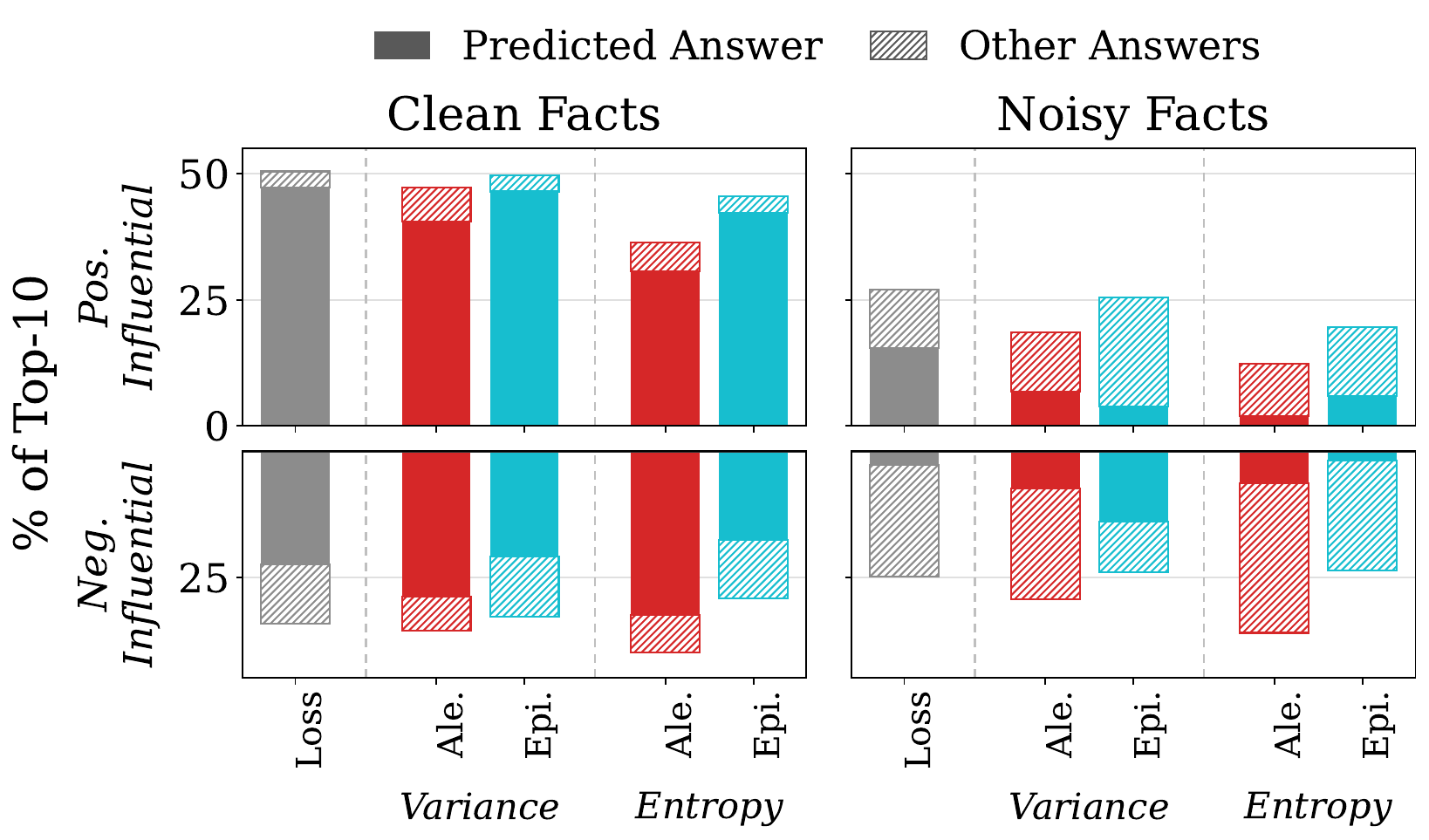}
\caption{Share of the ten most influential training
sentences that name the entity \texttt{[X]} of a fact with the predicted or any other candidate answer \texttt{[Y]}, for a GPT-2 model trained on Wikipedia.}
  \label{fig:lm-runner-up}
\end{figure}

\paragraph{Extension to Language Models.}
In contrast to the experimental setups discussed so far, a language model generates a sequence of tokens, i.e., it performs several classifications in succession instead of a single one.
Our estimators, however, only require a scalar that is differentiable in the parameters.
A natural choice is to aggregate the token-level uncertainties along a generation, with every token conditioned on the preceding ones \citep{grunefeld2026isotropic}, and we give the resulting estimators in \cref{app:sequences}.

Such an aggregate has to be chosen with care, since not every token contributes to the meaning of a generation.
The choice between answers, e.g., between Stockholm and Oslo, may be made at a single token, while the remaining tokens mostly carry uncertainty about the wording, e.g., ``\texttt{Stockholm}'' or ``\texttt{the city of Stockholm}''.
Whether to aggregate over all tokens or only over those that carry the answer depends on the question one wants to ask.

Further, the uncertainty can be restricted to the outcomes that are meaningful for a question, by normalizing the likelihoods over a set of candidate answers.
Consider a coin toss, which is usually modeled as binary, although the coin can also land on its edge.
The uncertainty is then conditioned on the outcome lying in the set, which is derived from the question, e.g., all capitals of the world for a question about a capital.
Whether to restrict the outcomes again depends on the question.
In our language model experiment, we restrict them, which makes the setup directly comparable to the CIFAR-10 experiment.

\paragraph{GPT-2.}
\label{sec:exp-llm}
We attribute the GPT-2-sized model of \citet{sindlinger2026undertheinfluence}, trained on Wikipedia, with a K-FAC approximation of the Hessian.
Queries are a subsample of facts from the BEAR benchmark \citep{wilandBEARUnifiedFramework2024}, e.g., ``\texttt{The capital of [X] is [Y].}'', which we complement by ambiguous facts similarly to \cref{sec:exp-lm} (cf.\ \cref{tab:lm-probes}).
The candidate answers of each query serve as its classes.
We report the share of the ten most influential training sentences that mention \texttt{[X]} with the predicted or another candidate answer in \cref{fig:lm-runner-up}.
The correlations between the components are reported in \cref{app:realistic-correlations}.
We additionally report results for the aggregated token uncertainties in \cref{app:sequences}.

For clean facts, all measures of influence agree: about half of their most positively influential sentences mention \texttt{[X]} with the predicted answer ($41$--$47\%$; $31\%$ for the aleatoric entropy influence), few with another answer ($3$--$7\%$).
However, a quarter of their most negatively influential sentences mention \texttt{[X]} with the predicted answer as well ($18$--$32\%$).
Unlike an image, which carries a single label, a sentence contributes a loss for every token, so sentences similar to the query can exert a large influence of either sign.
For noisy facts, sentences with other answers in contrast to the prediction gain relevance (up to $30\%$).\footnote{We attribute this to confounders such as single-entity mentions or the bare template, which rank highly for noisy facts, as also observed by \citet{sindlinger2026undertheinfluence}.}

\looseness=-1 For the aleatoric influences, sentences that mention \texttt{[X]} with an answer other than the prediction rank prominently among the negatively influential ones.
For the introductory example, ``\texttt{A Scandinavian country has its governmental seat in [Y].}''\footnote{The model indeed spreads its probability over Stockholm ($0.28$), Copenhagen ($0.22$), and Oslo ($0.21$).}, the most negative aleatoric entropy influence includes, e.g., \textit{``The location of the tournament alternated between the four Scandinavian capitals Copenhagen, Helsinki, Stockholm and Oslo''}.
Such sentences support no single answer, but make the choice of one harder.
More concretely, those naming at least two of the four most probable answers make up $9\%$ of its most negatively influential sentences.

The epistemic influences also rank sentences that mention \texttt{[X]} with another answer as positively influential, but many of their top sentences are not tied to \texttt{[X]} at all, e.g., \textit{``[\dots] the Edvard Munch Museum in Oslo [\dots]''} in the Scandinavian example.
We hypothesize that such sentences inform the model about the structure of the problem, here the region as a whole.

The loss influence only separates support for the prediction from support for the alternatives: sentences with the predicted answer versus another answer make up $15\%$ vs.\ $12\%$ of its most positively influential sentences, and $3\%$ vs.\ $22\%$ of its most negatively influential ones.
In the Scandinavian example, all ten of its most positively influential sentences name Stockholm, and its most negatively influential ones other capitals, e.g., \textit{``[\dots] the Sixth Scandinavian Congress of Mathematicians held in Copenhagen''}. 
Sentences that may help explain how the uncertainty arises or is resolved rank lower under the loss influence.
For example, the tournament sentence above is not among its fifty most positively or negatively influential sentences.

\section{Related Work}

\looseness=-1 Most work on data attribution targets the counterfactual LOO effect and focuses on estimating it efficiently, with IFs as the standard choice \citep{dengSurveyDataAttribution2025}.
Unrolling \citep{baeTrainingDataAttribution2024a} and metagradient methods \citep{ilyasMAGICNearOptimalData2025} promise closer alignment with exact retraining.
They are orthogonal to our work: we change the quantity whose LOO change is estimated, not the estimator.

\looseness=-1 Similarly to our work, several studies take a Bayesian perspective on IFs, either to address the sensitivity of influence estimates to training stochasticity and general brittleness~\citep{nguyenBayesianApproachAnalysing2023a, mlodozeniecDistributionalTrainingData2025a} or to avoid inverting the Hessian \citep{kreerBayesianInfluenceFunctions2026, panDaunceDataAttribution2025a}.
In all of these, uncertainty is a means to improve standard influence estimates.
We instead attribute the predictive uncertainty itself, asking not only which data support a prediction, but which make it certain or ambiguous.

Another line of work revisits the observable $\phi$, i.e., the quantity whose LOO change is estimated.
Beyond the standard query loss (\cref{sec:classical-if}), \citet{kowalConceptInfluenceLeveraging2026} attribute the activation of interpretable concept directions, such as linear probes or sparse-autoencoder features, to trace abstract model behaviors back to the training data.
Closest to our work, \citet{tailor2026a} attribute the information lost for a query, i.e., the increase in its predictive entropy when a subset of the training data is withheld.
They compute this quantity in closed form under a Gaussian-process surrogate with fixed observation noise, and relax it to a submodular information gain to select influential subsets greedily.
By fixing the noise, however, they target only the epistemic part of the predictive uncertainty (\cref{app:tailor}).
They thus miss the data that resolve the ambiguity between answers, and cannot detect when the two parts cancel in the total (\cref{sec:exp-exact,sec:exp-realistic}).

\section{Conclusion}
\label{sec:conclusion}

\looseness=-1 This work is the first to frame data attribution in terms of uncertainty reduction, measuring the influence of a training example on a query by the change in predictive uncertainty that its removal causes.
This change decomposes into an epistemic part, which measures how much a training example informs the model about the structure of a problem, and an aleatoric part, which measures how much it resolves the ambiguity between competing answers.
We define these influences through exact retraining and derive closed-form approximations that reuse the curvature of influence functions.
The classical loss-based influence function is closely connected to total uncertainty, which our decomposition further refines.

\paragraph{Implications.}
Our decomposition is most useful for ambiguous queries, where the aleatoric and epistemic influences differ and can partially cancel in the total.
We discuss two examples of applications for which the loss influence alone is insufficient.

One example is data curation and debugging.
Mislabeled or contradictory training examples likely add ambiguity rather than ``knowledge'', and may thus carry a large aleatoric influence, which the loss influence cannot isolate.
For an uncertain prediction, a high aleatoric influence of a few training examples may then indicate conflicting data that need inspection, whereas its absence may indicate a lack of evidence, which data similar to the examples with a high epistemic influence might reduce.
The epistemic influence quantifies how much uncertainty a labeled example removed, and may thereby complement epistemic uncertainty sampling \citep{nguyenHowMeasureUncertainty2022}, which selects examples before their effect is known.
The aleatoric influence may likewise identify ambiguity that requires further features or modalities rather than more examples \citep{hoarauReducingAleatoricEpistemic2026}.

\looseness=-1 Another example is creator compensation.
Consider again a model that generates a song on user request.
It was trained on many songs by many artists and likely gained little ``knowledge'' from any single one, so that each training song may have only a small epistemic influence on the generated song, similarly to the factual statements produced by a language model (\cref{sec:exp-lm}).
Which song the model generates, out of the many possible ones, may instead be decided by a few songs that resolve this ambiguity, and their influence is aleatoric.
The loss influence, as a rescaling of the total variance influence, cannot separate the songs from which the model learned the genre from those it drew on for this specific output, and may miss a song that does both, since the two contributions can cancel.
A scheme that compensates creators for a specific output requires this distinction.

\paragraph{Limitations.}
\looseness=-1 To the best of our knowledge, this is the first attempt to consider data attribution from the point of view of epistemic and aleatoric uncertainty.
We do not claim to provide the full range of possible experimental settings in which this distinction could be relevant.
In scope of this work, we illustrate the approach on synthetic problems, a small language example, an image classifier, and a GPT-2 type language model.
In these settings, our findings are consistent, but other architectures, scales, and tasks remain to be tested.
Moreover, we only consider removing single training examples.
We leave extensions beyond that, e.g., to group-level effects via interaction-aware influence functions \citep{heoInteractionAwareInfluenceFunctions2026}, to future work.

\subsection*{AI Use Statement}
We used Anthropic's Claude models Fable 5, 5.1, and 5.2 and Opus 4.8, 5, and 5.5, and OpenAI's ChatGPT as assistive tools during this project. 
We used them to improve the grammar, style, and clarity of early drafts, which were subsequently fully revised by the authors. 
The research questions, experimental design, analysis, and interpretation of results are entirely their own.
We also used Anthropic's Claude models for coding assistance, i.e., implementation of our experiments, plotting, and refactoring, and OpenAI's ChatGPT for assistance in the mathematical derivations. 
All experimental logic was specified by the authors, and all AI-assisted output was reviewed and validated by them.
The authors take full responsibility for the content of this work.

\subsubsection*{Acknowledgements}
We thank Stanislav Kruglik and Søren Otto Forchhammer for valuable feedback throughout the project.
This work was supported by the Danish Data Science Academy (funded by the Novo Nordisk Foundation (NNF21SA0069429) and Villum Fonden (40516)), as well as a research grant VIL60860 from Villum Fonden.

\bibliography{references}

\clearpage
\appendix
\crefalias{section}{appendix}
\thispagestyle{empty}

% Supplementary material: To improve readability, you must use a single-column format for the supplementary material.
\onecolumn
\aistatstitle{Separating Ambiguity from Ignorance: \\ Explaining Data Influence by Uncertainty Reduction: \\
Supplementary Materials}

\section{Derivation of the Non-Retraining Approximations}
\label{app:uncertainty-derivations}

For completeness, we derive the non-retraining approximations of \cref{sec:approximation}.
Following the upweighting convention of \cref{eq:loo_risk}, let
\begin{equation}
    \widehat\theta_{\epsilon,j}
    :=
    \arg\min_\theta
    \left\{
        \mathcal R(\theta)
        +
        \epsilon\,\ell(\theta,z_j)
    \right\}.
    \label{eq:app-perturbed-mode}
\end{equation}
The full-data solution corresponds to $\epsilon=0$, while removal of $z_j$ corresponds to $\epsilon=-1$.

\paragraph{Posterior response.}
We use the local Laplace approximation
\begin{equation}
    q_{\epsilon,j}(\theta)
    =
    \mathcal N
    \left(
        \widehat\theta_{\epsilon,j},
        H_{\epsilon,j}^{-1}
    \right),
    \label{eq:app-perturbed-posterior}
\end{equation}
where
\begin{equation}
    H_{\epsilon,j}
    :=
    \left.
    \nabla_\theta^2
    \left[
        \mathcal R(\theta)
        +
        \epsilon\,\ell(\theta,z_j)
    \right]
    \right|_{\theta=\widehat\theta}.
    \label{eq:app-perturbed-hessian}
\end{equation}
At $\epsilon=0$, we write
\begin{equation}
    g_j
    :=
    \nabla_\theta\ell(\widehat\theta,z_j),
    \qquad
    H
    :=
    \nabla_\theta^2\mathcal R(\widehat\theta),
    \qquad
    H_j
    :=
    \nabla_\theta^2\ell(\widehat\theta,z_j).
    \label{eq:app-training-quantities}
\end{equation}

Differentiating the first-order optimality condition of \cref{eq:app-perturbed-mode} gives the standard influence-function response of the fitted parameters,
\begin{equation}
    \left.
    \frac{d\widehat\theta_{\epsilon,j}}
         {d\epsilon}
    \right|_{\epsilon=0}
    =
    -H^{-1}g_j.
    \label{eq:app-mode-response}
\end{equation}

For the covariance, the matrix-inverse derivative identity gives
\begin{equation}
    \left.
    \frac{dH_{\epsilon,j}^{-1}}
         {d\epsilon}
    \right|_{\epsilon=0}
    =
    -H^{-1}
    \left.
    \frac{dH_{\epsilon,j}}
         {d\epsilon}
    \right|_{\epsilon=0}
    H^{-1}.
    \label{eq:app-inverse-derivative}
\end{equation}
The exact Hessian of the upweighted objective depends on $\epsilon$ in two ways: the loss of $z_j$ is explicitly weighted by $\epsilon$, and the Hessian is evaluated at the $\epsilon$-dependent optimum $\widehat\theta_{\epsilon,j}$.
We retain the first dependence and neglect the second, giving\footnote{Keeping both dependencies gives
\[
    \left.
    \frac{d}{d\epsilon}
    \nabla_\theta^2
    \left[
        \mathcal R(\theta)
        +
        \epsilon\,\ell(\theta,z_j)
    \right]_{\theta=\widehat\theta_{\epsilon,j}}
    \right|_{\epsilon=0}
    =
    H_j
    +
    \nabla_\theta^3\mathcal R(\widehat\theta)
    \left[
        \left.
        \frac{d\widehat\theta_{\epsilon,j}}
             {d\epsilon}
        \right|_{\epsilon=0}
    \right]
    =
    H_j
    -
    \nabla_\theta^3\mathcal R(\widehat\theta)
    [H^{-1}g_j].
\]
Our approximation neglects the second term, which accounts for the dependence of the Hessian on the evaluation point $\widehat\theta_{\epsilon,j}$.
It is of the same order in $\epsilon$ as $H_j$ and changes only the covariance shift, not the total influences.
We computed it exactly for the synthetic models of \cref{sec:exp-exact} and found that including it does not improve agreement with exact LOO in either model.
For noisy queries, the correlation of the epistemic entropy and variance influences with their exact counterparts changes from $0.71$ and $0.75$ to $0.55$ and $0.66$ in the logistic regression, and remains negligible in the MLP ($-0.20$ and $-0.19$ without the term, $-0.07$ and $-0.06$ with it).
The total influences, which do not involve the term, agree equally poorly with exact LOO in the MLP (\cref{app:approx-accuracy}), so the term does not explain this gap.
}
\begin{equation}
    \left.
    \frac{dH_{\epsilon,j}}
         {d\epsilon}
    \right|_{\epsilon=0}
    =
    H_j.
    \label{eq:app-hessian-response}
\end{equation}
Substituting \cref{eq:app-hessian-response} into \cref{eq:app-inverse-derivative} gives
\begin{equation}
    \left.
    \frac{dH_{\epsilon,j}^{-1}}
         {d\epsilon}
    \right|_{\epsilon=0}
    =
    -H^{-1}H_jH^{-1}.
    \label{eq:app-covariance-response}
\end{equation}

\paragraph{Predictive response.}
For query $x'$ and class $c$, we write
\begin{equation}
    \widehat p_c(\epsilon)
    :=
    p(Y'=c\mid x',\widehat\theta_{\epsilon,j}),
    \qquad
    a_c(\epsilon)
    :=
    \nabla_\theta
    p(Y'=c\mid x',\widehat\theta_{\epsilon,j})
    \label{eq:app-query-quantities}
\end{equation}
for the class probability at the upweighted mode and its parameter gradient there, and $\widehat p_c := \widehat p_c(0)$ and $a_c := a_c(0)$ for their values at the unperturbed model.
We use the linearized Laplace approximation \citep{immerImprovingPredictionsBayesian2021}, which treats the logits $f(\theta)\in\mathbb R^K$ of the query as linear in the parameters,
\begin{equation}
    f(\theta)
    =
    f(\widehat\theta)
    +
    J(\theta-\widehat\theta),
    \qquad
    J := \nabla_\theta f(\widehat\theta).
    \label{eq:app-logit-linearization}
\end{equation}
The class probability is the softmax of the logits, and we expand it to first order around the perturbed mode, as in the delta method,
\begin{equation}
    p(Y'=c\mid x',\theta)
    \approx
    \widehat p_c(\epsilon)
    +
    a_c(\epsilon)^\top(\theta-\widehat\theta_{\epsilon,j}).
    \label{eq:app-predictive-linearization}
\end{equation}

Since $q_{\epsilon,j}$ is Gaussian with covariance $H_{\epsilon,j}^{-1}$, the posterior variance follows from \cref{eq:app-predictive-linearization} as
\begin{equation}
    v_{x',c}(\epsilon)
    :=
    a_c(\epsilon)^\top H_{\epsilon,j}^{-1}a_c(\epsilon)
    \approx
    \operatorname{Var}_{q_{\epsilon,j}}\!\big[p(Y'=c\mid x',\Theta)\big].
    \label{eq:app-v-epsilon}
\end{equation}
For the special case of the unperturbed model, i.e., $\epsilon = 0$, we write $v_{x',c} := v_{x',c}(0)$.

The class probability $\widehat p_c(\epsilon)$ and its variance $v_{x',c}(\epsilon)$ are the quantities through which the uncertainty components depend on $\epsilon$; we therefore estimate the leave-one-out change from their responses to upweighting $z_j$.
Using \cref{eq:app-mode-response} and the chain rule, the class-probability response defines $s_{j\to(x',c)} := a_c^\top H^{-1}g_j$ through
\begin{equation}
    \left.
    \frac{d\widehat p_c(\epsilon)}
         {d\epsilon}
    \right|_{\epsilon=0}
    \approx
    a_c^\top \left(-H^{-1}g_j\right)
    =
    -s_{j\to(x',c)}.
    \label{eq:app-probability-response}
\end{equation}

The variance depends on $\epsilon$ through the covariance $H_{\epsilon,j}^{-1}$ and through the gradient $a_c(\epsilon)$, which moves with the mode.
By the chain rule and \cref{eq:app-mode-response}, the gradient responds as
\begin{equation}
    \left.
    \frac{da_c(\epsilon)}{d\epsilon}
    \right|_{\epsilon=0}
    =
    B_c
    \left.
    \frac{d\widehat\theta_{\epsilon,j}}{d\epsilon}
    \right|_{\epsilon=0}
    =
    -B_cH^{-1}g_j,
    \label{eq:app-gradient-response}
\end{equation}
where $B_c := \nabla^2_\theta\, p(Y'=c\mid x',\widehat\theta)$ is the Hessian of the query's class probability.
Under the linearized logits (\cref{eq:app-logit-linearization}), it is
\begin{equation}
    B_c
    =
    J^\top
    \bigl[\nabla_f^2\, p_c\bigr]
    J,
    \label{eq:app-class-hessian}
\end{equation}
with $\nabla_f^2\, p_c$ the Hessian of the class probability with respect to the logits.
The product rule now gives the variance response,
\begin{equation}
    \left.
    \frac{dv_{x',c}(\epsilon)}
         {d\epsilon}
    \right|_{\epsilon=0}
    =
    a_c^\top
    \left.
    \frac{dH_{\epsilon,j}^{-1}}{d\epsilon}
    \right|_{\epsilon=0}
    a_c
    +
    2\,a_c^\top H^{-1}
    \left.
    \frac{da_c(\epsilon)}{d\epsilon}
    \right|_{\epsilon=0}.
\end{equation}
Using \cref{eq:app-covariance-response} for the first term and \cref{eq:app-gradient-response} for the second, it defines the covariance shift $r_{j\to(x',c)}$ and the mode shift $m_{j\to(x',c)}$ through
\begin{equation}
    \left.
    \frac{dv_{x',c}(\epsilon)}
         {d\epsilon}
    \right|_{\epsilon=0}
    \approx
    -r_{j\to(x',c)}
    -m_{j\to(x',c)},
    \label{eq:app-variance-response}
\end{equation}
with
\begin{equation}
    r_{j\to(x',c)}
    :=
    a_c^\top H^{-1}H_jH^{-1}a_c,
    \qquad
    m_{j\to(x',c)}
    :=
    2\,a_c^\top H^{-1}B_cH^{-1}g_j.
    \label{eq:app-variance-shifts}
\end{equation}
Like $s_{j\to(x',c)}$, the mode shift is a classical influence score.
It is the influence of $z_j$ on the variance $a_c(\theta)^\top H^{-1}a_c(\theta)$ at fixed covariance, whose gradient $2B_cH^{-1}a_c$ takes the place of $a_c$ as the query direction.

\paragraph{Mode shift of softmax outputs.}
For softmax outputs, the mode shift has a closed form in the probability shifts of the classes, which we use to simplify the entropy influences below.
The gradient of the class probability is
\begin{equation}
    \nabla_\theta p(Y'=c\mid x',\theta)
    =
    p_c(\theta)
    \Big(
        \nabla_\theta f_c(\theta)
        -
        \sum_{k=1}^K p_k(\theta)\,\nabla_\theta f_k(\theta)
    \Big),
    \label{eq:app-softmax-gradient}
\end{equation}
with $p_k(\theta) := p(Y'=k\mid x',\theta)$.
Since the logit gradients are constant under \cref{eq:app-logit-linearization}, the gradient $a_c(\epsilon)$ depends on $\epsilon$ only through the class probabilities, and differentiating \cref{eq:app-softmax-gradient} at $\theta=\widehat\theta_{\epsilon,j}$ with respect to $\epsilon$ gives
\begin{equation}
    \left.
    \frac{da_c(\epsilon)}{d\epsilon}
    \right|_{\epsilon=0}
    =
    \left.
    \frac{d\widehat p_c(\epsilon)}{d\epsilon}
    \right|_{\epsilon=0}
    \frac{a_c}{\widehat p_c}
    -
    \widehat p_c
    \sum_{k=1}^K
    \left.
    \frac{d\widehat p_k(\epsilon)}{d\epsilon}
    \right|_{\epsilon=0}
    \nabla_\theta f_k(\widehat\theta).
\end{equation}
By \cref{eq:app-softmax-gradient}, $\nabla_\theta f_k(\widehat\theta) = a_k/\widehat p_k + \sum_{l} \widehat p_l\,\nabla_\theta f_l(\widehat\theta)$, and the responses of the class probabilities sum to zero, so the logit gradients can be replaced by $a_k/\widehat p_k$.
With \cref{eq:app-probability-response,eq:app-gradient-response}, this reads
\begin{equation}
    B_cH^{-1}g_j
    =
    \frac{s_{j\to(x',c)}}{\widehat p_c}\,a_c
    -
    \widehat p_c
    \sum_{k=1}^K
    \frac{s_{j\to(x',k)}}{\widehat p_k}\,a_k,
    \label{eq:app-gradient-closed-form}
\end{equation}
and inserting it into \cref{eq:app-variance-shifts} gives
\begin{equation}
    m_{j\to(x',c)}
    =
    2\sum_{k=1}^{K}
    \bigl(\mathbf 1[k=c]-\widehat p_c\bigr)\,
    \frac{v_{x',ck}}{\widehat p_k}\,
    s_{j\to(x',k)},
    \label{eq:app-mode-shift-closed-form}
\end{equation}
where $v_{x',ck} := a_c^\top H^{-1}a_k$ is the posterior covariance of the probabilities of classes $c$ and $k$, so that $v_{x',cc} = v_{x',c}$.
Since the class probabilities sum to one, their gradients sum to zero, and hence
\begin{equation}
    \sum_{c=1}^K v_{x',ck} = 0
    \qquad\text{for every class } k.
    \label{eq:app-covariance-sum}
\end{equation}

\paragraph{From responses to influences.}

For any uncertainty component $U^\bullet(\epsilon)$, the exact leave-one-out change is
\[
    U^\bullet(-1)-U^\bullet(0).
\]
We approximate this finite change by the first-order Taylor expansion around the full-data solution,
\begin{equation}
    U^\bullet(-1)-U^\bullet(0)
    \approx
    -
    \left.
    \frac{dU^\bullet(\epsilon)}
         {d\epsilon}
    \right|_{\epsilon=0}.
    \label{eq:app-loo-taylor}
\end{equation}

\subsection*{Uncertainty Response: Entropy Influences}

We proceed in three steps.
We first express each uncertainty component as a function of the upweighting parameter $\epsilon$, giving closed forms in terms of the perturbed moments $\widehat p_c(\epsilon)$ and $v_{x',c}(\epsilon)$.
We then differentiate these at $\epsilon=0$ to obtain their sensitivity to upweighting $z_j$, following the regime of \citet{kohUnderstandingBlackboxPredictions2017}.
Finally, extrapolating to full removal ($\epsilon=-1$) yields the leave-one-out influence estimators.

Estimating the entropy of the model requires a probabilistic view over the class probabilities, so we now treat each class probability as the random variable $P_{\epsilon,c}$, capitalized to distinguish it from its value $\widehat p_c(\epsilon)$ at the mode.
For class $c$, write
\[
    P_{\epsilon,c}
    :=
    p(Y'=c\mid x',\Theta),
    \qquad
    \Theta\sim q_{\epsilon,j}.
\]
By \cref{eq:app-predictive-linearization},
\begin{equation}
    P_{\epsilon,c}
    \approx
    \widehat p_c(\epsilon)
    +
    \delta_{\epsilon,c},
    \qquad
    \delta_{\epsilon,c}
    :=
    a_c(\epsilon)^\top
    (\Theta-\widehat\theta_{\epsilon,j}).
    \label{eq:app-probability-fluctuation}
\end{equation}
Since $q_{\epsilon,j}$ is centered at $\widehat\theta_{\epsilon,j}$,
\begin{equation}
    \mathbb E[\delta_{\epsilon,c}]
    =
    0,
    \qquad
    \mathbb E[\delta_{\epsilon,c}^2]
    =
    v_{x',c}(\epsilon).
    \label{eq:app-delta-moments}
\end{equation}
Consequently,
\[
    \mathbb E[P_{\epsilon,c}]
    \approx
    \widehat p_c(\epsilon).
\]

The total predictive entropy is the entropy of the mean predictive distribution,
\begin{equation}
    \ent^T_{x'}(\epsilon)
    =
    -\sum_{c=1}^K
    \mathbb E[P_{\epsilon,c}]
    \log\mathbb E[P_{\epsilon,c}],
    \label{eq:app-total-entropy-mean}
\end{equation}
so substituting $\mathbb E[P_{\epsilon,c}]\approx\widehat p_c(\epsilon)$ gives
\begin{equation}
    \ent^T_{x'}(\epsilon)
    \approx
    -\sum_{c=1}^K
    \widehat p_c(\epsilon)
    \log\widehat p_c(\epsilon).
    \label{eq:app-total-entropy}
\end{equation}

\paragraph{Aleatoric entropy.}
The aleatoric component is the expected conditional entropy, the posterior average of the entropy of the predictive at fixed $\Theta$,
\begin{equation}
    \ent^A_{x'}(\epsilon)
    =
    \mathbb E_{q_{\epsilon,j}}
    \big[
        \ent[Y'\mid x',\Theta]
    \big]
    =
    \mathbb E_{q_{\epsilon,j}}
    \left[
        -\sum_{c=1}^K
        P_{\epsilon,c}
        \log P_{\epsilon,c}
    \right].
    \label{eq:app-aleatoric-entropy-exact}
\end{equation}
The expansion has to be of second order here and for the epistemic component below: the first-order fluctuation of $P_{\epsilon,c}$ around the posterior mean vanishes in expectation, so the posterior spread enters only through the second-order term.
For
\[
    f(p):=-p\log p,
\]
a second-order Taylor expansion around $\widehat p_c(\epsilon)$ gives
\begin{equation}
\begin{aligned}
    f(\widehat p_c(\epsilon)+\delta_{\epsilon,c})
    \approx{}&
    f(\widehat p_c(\epsilon))
    +
    f'(\widehat p_c(\epsilon))
    \delta_{\epsilon,c}
    \\
    &+
    \frac12
    f''(\widehat p_c(\epsilon))
    \delta_{\epsilon,c}^2.
\end{aligned}
\label{eq:app-entropy-taylor}
\end{equation}
Since
\[
    f''(p)
    =
    -\frac{1}{p},
\]
taking the posterior expectation of \cref{eq:app-entropy-taylor} and using \cref{eq:app-delta-moments} gives
\begin{equation}
    \ent^A_{x'}(\epsilon)
    \approx
    -\sum_{c=1}^K
    \widehat p_c(\epsilon)
    \log\widehat p_c(\epsilon)
    -
    \frac12
    \sum_{c=1}^K
    \frac{
        v_{x',c}(\epsilon)
    }{
        \widehat p_c(\epsilon)
    }.
    \label{eq:app-aleatoric-entropy}
\end{equation}

\paragraph{Epistemic entropy.}
The epistemic component is the mutual information between $Y'$ and $\Theta$, which equals the posterior average of the KL divergence from each parameter's predictive $p(Y'\mid x',\Theta)$ to the marginal predictive $\overline p_{\epsilon}(\cdot):=\mathbb E_{\Theta\sim q_{\epsilon,j}}[p(Y'\mid x',\Theta)]$,
\begin{equation}
    \ent^E_{x'}(\epsilon)
    =
    \mi[Y';\Theta\mid x',q_{\epsilon,j}]
    =
    \mathbb E_{\Theta\sim q_{\epsilon,j}}
    \Big[
        \operatorname{KL}\!\big(
            p(Y'\mid x',\Theta)
            \,\big\|\,
            \overline p_{\epsilon}
        \big)
    \Big].
    \label{eq:app-epistemic-entropy-kl}
\end{equation}

Writing the KL divergence out over classes and abbreviating $P_{\epsilon,c} := p(Y'=c\mid x',\Theta)$ and $\overline p_{\epsilon,c} := \overline p_{\epsilon}(c) = \mathbb E_{q_{\epsilon,j}}[P_{\epsilon,c}]$ for the parameter and marginal predictives, this reads
\begin{equation}
    \ent^E_{x'}(\epsilon)
    =
    \mathbb E_{q_{\epsilon,j}}
    \left[
        \sum_{c=1}^K
        P_{\epsilon,c}
        \log
        \frac{
            P_{\epsilon,c}
        }{
            \overline p_{\epsilon,c}
        }
    \right].
    \label{eq:app-epistemic-entropy-exact}
\end{equation}
Now, under the predictive linearization \cref{eq:app-predictive-linearization}, we use $\overline p_{\epsilon,c}\approx\widehat p_c(\epsilon)$.
Substituting $P_{\epsilon,c}\approx \widehat p_c(\epsilon)+\delta_{\epsilon,c}$ gives
\[
\begin{aligned}
    &
    (\widehat p_c(\epsilon)+\delta_{\epsilon,c})
    \log
    \frac{
        \widehat p_c(\epsilon)+\delta_{\epsilon,c}
    }{
        \widehat p_c(\epsilon)
    }
    \\
    &\quad=
    (\widehat p_c(\epsilon)+\delta_{\epsilon,c})
    \log
    \left(
        1+
        \frac{
            \delta_{\epsilon,c}
        }{
            \widehat p_c(\epsilon)
        }
    \right).
\end{aligned}
\]
Using the expansion
\[
    \log(1+x)
    =
    x-\frac12x^2+\mathcal O(x^3),
\]
we obtain, up to second order in $\delta_{\epsilon,c}$,
\begin{equation}
\begin{aligned}
    &
    (\widehat p_c(\epsilon)+\delta_{\epsilon,c})
    \log
    \left(
        1+
        \frac{
            \delta_{\epsilon,c}
        }{
            \widehat p_c(\epsilon)
        }
    \right)
    \\
    &\qquad\approx
    \delta_{\epsilon,c}
    +
    \frac{
        \delta_{\epsilon,c}^2
    }{
        2\widehat p_c(\epsilon)
    }.
\end{aligned}
\label{eq:app-mi-taylor}
\end{equation}
Taking the posterior expectation and using \cref{eq:app-delta-moments} gives
\begin{equation}
    \ent^E_{x'}(\epsilon)
    \approx
    \frac12
    \sum_{c=1}^K
    \frac{
        v_{x',c}(\epsilon)
    }{
        \widehat p_c(\epsilon)
    }.
    \label{eq:app-epistemic-entropy}
\end{equation}

We now differentiate the three component approximations.
For the total entropy,
\begin{align}
    \left.
    \frac{d\ent^T_{x'}(\epsilon)}
         {d\epsilon}
    \right|_{\epsilon=0}
    &\approx
    -\sum_{c=1}^K
    (\log\widehat p_c+1)
    \left.
    \frac{d\widehat p_c(\epsilon)}
         {d\epsilon}
    \right|_{\epsilon=0}
    \nonumber\\
    &\approx
    \sum_{c=1}^K
    (\log\widehat p_c+1)
    s_{j\to(x',c)}
    \nonumber\\
    &=
    \sum_{c=1}^K
    \log\widehat p_c\,
    s_{j\to(x',c)},
    \label{eq:app-total-entropy-response}
\end{align}
where the constant term drops because $\sum_{c=1}^K s_{j\to(x',c)}=0$: the class probabilities sum to one, so their responses sum to zero.

For the posterior-variance term, \cref{eq:app-probability-response,eq:app-variance-response} give
\begin{align}
    \left.
    \frac{d}{d\epsilon}
    \frac{
        v_{x',c}(\epsilon)
    }{
        \widehat p_c(\epsilon)
    }
    \right|_{\epsilon=0}
    &=
    \frac{
        \left.
        \frac{dv_{x',c}(\epsilon)}
             {d\epsilon}
        \right|_{\epsilon=0}
    }{
        \widehat p_c
    }
    -
    \frac{
        v_{x',c}
        \left.
        \frac{d\widehat p_c(\epsilon)}
             {d\epsilon}
        \right|_{\epsilon=0}
    }{
        \widehat p_c^{\,2}
    }
    \nonumber\\
    &\approx
    -\frac{
        r_{j\to(x',c)}
        +
        m_{j\to(x',c)}
    }{
        \widehat p_c
    }
    +
    \frac{
        v_{x',c}
        s_{j\to(x',c)}
    }{
        \widehat p_c^{\,2}
    }.
    \label{eq:app-ratio-response}
\end{align}
Summed over the classes, the mode shifts simplify.
Inserting the closed form \cref{eq:app-mode-shift-closed-form} and exchanging the two sums,
\begin{align}
    \sum_{c=1}^K
    \frac{m_{j\to(x',c)}}{\widehat p_c}
    &=
    2\sum_{k=1}^K
    \frac{s_{j\to(x',k)}}{\widehat p_k}
    \Big(
        \frac{v_{x',k}}{\widehat p_k}
        -
        \sum_{c=1}^K v_{x',ck}
    \Big)
    \nonumber\\
    &=
    2\sum_{c=1}^K
    \frac{
        v_{x',c}
        s_{j\to(x',c)}
    }{
        \widehat p_c^{\,2}
    },
    \label{eq:app-mode-shift-sum}
\end{align}
where the inner sum vanishes by \cref{eq:app-covariance-sum}.
The response of the epistemic entropy \cref{eq:app-epistemic-entropy} is therefore
\begin{equation}
    \left.
    \frac{d\ent^E_{x'}(\epsilon)}
         {d\epsilon}
    \right|_{\epsilon=0}
    \approx
    -\frac12
    \sum_{c=1}^K
    \left(
        \frac{
            r_{j\to(x',c)}
        }{
            \widehat p_c
        }
        +
        \frac{
            v_{x',c}
            s_{j\to(x',c)}
        }{
            \widehat p_c^{\,2}
        }
    \right).
    \label{eq:app-epistemic-entropy-response}
\end{equation}

Combining \cref{eq:app-total-entropy-response,eq:app-epistemic-entropy-response} with the first-order deletion approximation (\cref{eq:app-loo-taylor}) yields
\begin{equation}
\begin{aligned}
    \widetilde{\mathcal I}^{\ent,T}_{j\to x'}
    &=
    -\sum_{c=1}^K
    \log\widehat p_c\,
    s_{j\to(x',c)},
    \\
    \widetilde{\mathcal I}^{\ent,A}_{j\to x'}
    &=
    -\sum_{c=1}^K
    \log\widehat p_c\,
    s_{j\to(x',c)}
    -
    \frac12
    \sum_{c=1}^K
    \frac{
        r_{j\to(x',c)}
    }{
        \widehat p_c
    }
    \\
    &\qquad
    -
    \frac12
    \sum_{c=1}^K
    \frac{
        v_{x',c}
        s_{j\to(x',c)}
    }{
        \widehat p_c^{\,2}
    },
    \\
    \widetilde{\mathcal I}^{\ent,E}_{j\to x'}
    &=
    \frac12
    \sum_{c=1}^K
    \frac{
        r_{j\to(x',c)}
    }{
        \widehat p_c
    }
    +
    \frac12
    \sum_{c=1}^K
    \frac{
        v_{x',c}
        s_{j\to(x',c)}
    }{
        \widehat p_c^{\,2}
    }.
\end{aligned}
\label{eq:app-entropy-influences}
\end{equation}
The approximate influences preserve the additive decomposition,
\begin{equation}
    \widetilde{\mathcal I}^{\ent,T}_{j\to x'}
    =
    \widetilde{\mathcal I}^{\ent,A}_{j\to x'}
    +
    \widetilde{\mathcal I}^{\ent,E}_{j\to x'}.
    \label{eq:app-entropy-additivity}
\end{equation}

\subsection*{Uncertainty Response: Variance Influences}
For the variance-based decomposition we follow the same three steps as for the entropy influence: we first write each variance component in closed form as a function of the upweighting parameter $\epsilon$, then differentiate at $\epsilon=0$ to obtain its sensitivity to upweighting $z_j$, and finally extrapolate to full removal ($\epsilon=-1$) for the leave-one-out estimate.

The probabilistic view over the class probabilities carries over unchanged.
For class $c$ we again use the random class probability
\begin{equation}
    P_{\epsilon,c} := p(Y' = c \mid x', \Theta), \qquad \Theta \sim q_\epsilon,
\end{equation}
whose first two moments follow directly from the moments of $\delta_{\epsilon,c}$ in \cref{eq:app-delta-moments},
\begin{equation}\label{eq:app-var-moments}
    \mathbb{E}[P_{\epsilon,c}] \approx \widehat p_c(\epsilon),
    \qquad
    \operatorname{Var}(P_{\epsilon,c}) \approx v_{x',c}(\epsilon).
\end{equation}

Since the marginal target indicator $Y'_c$ is Bernoulli with success probability $\mathbb E[P_{\epsilon,c}]$, its total variance is
\begin{equation}
    \varname^T_{x',c}(\epsilon)
    \approx
    \widehat p_c(\epsilon)
    \bigl(1-\widehat p_c(\epsilon)\bigr).
    \label{eq:app-total-variance}
\end{equation}

The aleatoric component is
\begin{align}
    \varname^A_{x',c}(\epsilon)
    &=
    \mathbb E
    \left[
        P_{\epsilon,c}
        (1-P_{\epsilon,c})
    \right]
    \nonumber\\
    &=
    \mathbb E[P_{\epsilon,c}]
    -
    \mathbb E[P_{\epsilon,c}^2].
    \label{eq:app-aleatoric-variance-start}
\end{align}
Using
\[
    \mathbb E[P_{\epsilon,c}^2]
    =
    \operatorname{Var}(P_{\epsilon,c})
    +
    \mathbb E[P_{\epsilon,c}]^2,
\]
together with \cref{eq:app-var-moments}, gives
\begin{equation}
    \varname^A_{x',c}(\epsilon)
    \approx
    \widehat p_c(\epsilon)
    \bigl(1-\widehat p_c(\epsilon)\bigr)
    -
    v_{x',c}(\epsilon).
    \label{eq:app-aleatoric-variance}
\end{equation}

The epistemic component is
\begin{equation}
    \varname^E_{x',c}(\epsilon)
    =
    \operatorname{Var}(P_{\epsilon,c})
    \approx
    v_{x',c}(\epsilon).
    \label{eq:app-epistemic-variance}
\end{equation}

Differentiating \cref{eq:app-total-variance} and using \cref{eq:app-probability-response},
\begin{equation}
    \left.
    \frac{d\varname^T_{x',c}(\epsilon)}
         {d\epsilon}
    \right|_{\epsilon=0}
    \approx
    -(1-2\widehat p_c)
    s_{j\to(x',c)}.
    \label{eq:app-total-variance-response}
\end{equation}
Similarly, from \cref{eq:app-aleatoric-variance,eq:app-variance-response},
\begin{equation}
    \left.
    \frac{d\varname^A_{x',c}(\epsilon)}
         {d\epsilon}
    \right|_{\epsilon=0}
    \approx
    -(1-2\widehat p_c)
    s_{j\to(x',c)}
    +
    r_{j\to(x',c)}
    +
    m_{j\to(x',c)},
    \label{eq:app-aleatoric-variance-response}
\end{equation}
while
\begin{equation}
    \left.
    \frac{d\varname^E_{x',c}(\epsilon)}
         {d\epsilon}
    \right|_{\epsilon=0}
    \approx
    -r_{j\to(x',c)}
    -m_{j\to(x',c)}.
    \label{eq:app-epistemic-variance-response}
\end{equation}

Applying the first-order deletion approximation (\cref{eq:app-loo-taylor}) yields
\begin{equation}
\begin{aligned}
    \widetilde{\mathcal I}^{\varname,T}_{j\to(x',c)}
    &=
    (1-2\widehat p_c)
    s_{j\to(x',c)},
    \\
    \widetilde{\mathcal I}^{\varname,A}_{j\to(x',c)}
    &=
    (1-2\widehat p_c)
    s_{j\to(x',c)}
    -
    r_{j\to(x',c)}
    -
    m_{j\to(x',c)},
    \\
    \widetilde{\mathcal I}^{\varname,E}_{j\to(x',c)}
    &=
    r_{j\to(x',c)}
    +
    m_{j\to(x',c)}.
\end{aligned}
\label{eq:app-variance-influences}
\end{equation}
Again, the approximate influences preserve the additive decomposition,
\begin{equation}
    \widetilde{\mathcal I}^{\varname,T}_{j\to(x',c)}
    =
    \widetilde{\mathcal I}^{\varname,A}_{j\to(x',c)}
    +
    \widetilde{\mathcal I}^{\varname,E}_{j\to(x',c)}.
\end{equation}
With two classes, the closed form \cref{eq:app-mode-shift-closed-form} of the mode shift reduces to $m_{j\to(x',c)} = 2\,v_{x',c}\,(1-2\widehat p_c)\,s_{j\to(x',c)}/\bigl(\widehat p_c(1-\widehat p_c)\bigr)$, so the epistemic influence is the covariance shift plus the total influence, weighted by twice the ratio of epistemic to total variance.

\section{Local Curvature Assumption}
\label{app:convexity}

We derive our estimators under the assumption that $\mathcal R$ is twice continuously differentiable and that its Hessian $H=\nabla_\theta^2\mathcal R(\widehat\theta)$ at the fitted solution is positive definite (\cref{sec:preliminaries}), following the derivation of classical IFs \citep{kohUnderstandingBlackboxPredictions2017}.
This makes $H^{-1}$ positive definite, as required for the IF response and the Laplace covariance.
However, neural network objectives usually violate this assumption.
Their Hessians are degenerate and have negative eigenvalues \citep{sagunEmpiricalAnalysisHessian2018}, and retraining without $z_j$ can yield different minimizers depending on the initialization and the training trajectory.
This is one reason why IFs deviate from LOO retraining in deep models \citep{baeIfInfluenceFunctions2022a}.
Our experiments reflect this:
In the logistic regression, the loss influence and our estimators align closely with their counterparts, whereas in the MLP none of them do (\cref{app:approx-accuracy}).
Our estimators thus largely inherit the gap of IFs.

Applied IFs nonetheless remain meaningful in non-convex models.
\citet{baeIfInfluenceFunctions2022a} show that \textit{IFs with damping} approximate the \textit{proximal Bregman response function}, which reweights $z_j$ while keeping the model close to the trained one.
Since our estimators build on the same local approximations as IFs, we expect them to remain meaningful in the same sense.

Unrolling-based methods such as SOURCE \citep{baeTrainingDataAttribution2024a} and MAGIC \citep{ilyasMAGICNearOptimalData2025} avoid this local Hessian-inverse approximation by differentiating through the training trajectory.
They promise closer alignment with LOO retraining, and the same may hold for uncertainty influences estimated with them.
However, they require saved checkpoints or a replay of training, and MAGIC requires one pass through training per query.
This makes them costly in settings with many queries and rules them out when only the trained model is available.

\section{Complexity of the Non-Retraining Approximations}
\label{app:complexity}
Our estimators reuse the curvature machinery of standard influence functions and therefore require no additional curvature fitting.
The uncertainty decomposition does, however, introduce additional work at scoring time.
The interaction $s_{j\to(x',c)}=a_c^\top H^{-1}g_j$ has the form of a standard influence score, while $v_{x',c}=a_c^\top H^{-1}a_c$ is computed once per query and class and can be reused across training examples.
The mode shift $m_{j\to(x',c)}=2\,a_c^\top H^{-1}B_cH^{-1}g_j$ is a standard influence score as well, with the query direction $2B_cH^{-1}a_c$, which costs one Hessian-vector product of the class probability per query.
The main additional per-example operation is the curvature interaction $r_{j\to(x',c)}=a_c^\top H^{-1}H_jH^{-1}a_c$, which can be evaluated without explicitly forming $H_j$.

For label-wise variance attribution, the decomposition therefore requires one additional influence score and one curvature interaction per query and training example, independent of the number of classes.
Epistemic entropy attribution, however, additionally sums over classes and thus introduces a class dimension.
Fortunately, for softmax outputs $\|a_c\|=\mathcal O(\widehat p_c)$, implying $s_{j\to(x',c)}=\mathcal O(\widehat p_c)$ and $r_{j\to(x',c)},v_{x',c}=\mathcal O(\widehat p_c^2)$.
Consequently, both class-wise epistemic contributions are $\mathcal O(\widehat p_c)$ and vanish in the low-probability tail.
This decay motivates truncating the class sum to the high-probability region of the predictive distribution, using either a fixed top-$k$ or a cumulative-probability threshold.

\section{Relation to Subset-Level Information Loss Attribution}
\label{app:tailor}
The reading of the entropy influence of \cref{eq:uncertainty-loo} as information lost for a query is closely related to \citet{tailor2026a}.
They approximate a classification task by a regression kernel surrogate with fixed Gaussian noise, which lets them evaluate information loss in \textit{closed form} for a whole \emph{subset} $S$ rather than individual examples, i.e.,
\begin{equation}
    \mathcal I_{\mathrm{IL}}(S; x')
    :=
    \ent\!\left[f_{x'} \mid x', \mathcal D \setminus S\right]
    -
    \ent\!\left[f_{x'} \mid x', \mathcal D\right].
    \label{eq:tailor-infoloss}
\end{equation}
Here, $f_{x'}$ denotes the latent function value for the query $x'$ under their Gaussian-process surrogate.
They further relax this to an information-\emph{gain} criterion, asking which training data provides the most information when training from scratch on the subset $S$ only, i.e.,
\begin{equation}
    \mathcal I_{\mathrm{IG}}(S; x')
    :=
    \ent\!\left[f_{x'} \mid x'\right]
    -
    \ent\!\left[f_{x'} \mid x', S\right],
    \label{eq:tailor-infogain}
\end{equation}
For large observation noise $\sigma^2$ this formulation shares its leading-order term with \cref{eq:tailor-infoloss}.
In contrast to the information loss, the information gain is monotone and submodular in $S$, i.e., adding a training point to a smaller subset gains at least as much information as adding it to a larger one.
For such set functions, greedy selection of a subset of fixed size attains at least a fraction $1 - 1/e$ of the optimal value \citep{nemhauserAnalysisApproximationsMaximizing1978}, which \citet{tailor2026a} leverage to select influential subsets.

In doing so, \citet{tailor2026a} deliberately address group-level effects, which the standard LOO perspective we adopt does not capture \citep{patelWhenScoreBasedData2026}.
These benefits, however, rest on the regression surrogate with constant noise and relaxation to information they adopt, which reduces their total predictive information loss to an effectively epistemic-only quantity.
In genuine classification the aleatoric change does not cancel, and the total influence need not agree with the epistemic one, as we show in \cref{sec:experiments}.

Our contribution, in contrast to \citet{tailor2026a}, is to keep this split explicit rather than fix it by construction.
We do so at the level of individual training points, where the total, aleatoric, and epistemic influences admit closed-form, non-retraining estimators.
This follows the standard practice in data attribution of treating influence as additive, i.e., scoring a group by the sum of its members' individual scores \citep{parkTRAKAttributingModel2023a, kohAccuracyInfluenceFunctions2019a}.
Additivity neglects interactions between training points and can fail even in linear regression \citep{huMostInfluentialSubset2024}.
Retaining the split at the group level is considerably harder, and we leave it to future work, with \citet{heoInteractionAwareInfluenceFunctions2026} as a potential starting point.

\section{Relation to Bayesian Influence Functions}
\label{app:kreer}

\citet{kreerBayesianInfluenceFunctions2026} replace the point estimate $\widehat\theta$ of classical influence functions by a distribution over parameters and measure influence as the response of a \emph{posterior expectation} to reweighting a training point.
Since our uncertainty components are themselves posterior quantities, this Bayesian perspective is a natural alternative starting point.

\subsection{Bayesian Influence Functions}
\label{app:kreer-bif}

\paragraph{From point estimates to posterior expectations.}
Classical influence functions ask how an observable $\phi(\widehat\theta)$ at the trained parameters responds to upweighting $z_j$ (\cref{eq:influence-up}).
\citet{kreerBayesianInfluenceFunctions2026} instead ask how its posterior expectation responds.
Applying the reweighting of a training point $z_j$ \cref{eq:loo_risk} to the model's posterior, the reweighted posterior is $p_\epsilon(\theta)\propto\exp(-\mathcal R(\theta)-\epsilon\,\ell(\theta,z_j))$, and differentiating under the integral gives
\begin{equation}
    \mathrm{BIF}(z_j;\phi)
    :=
    \left.\frac{d}{d\epsilon}\,\mathbb E_{p_\epsilon}[\phi(\Theta)]\right|_{\epsilon=0}
    =
    -\operatorname{Cov}_{p}\!\big(\ell_j(\Theta),\phi(\Theta)\big),
    \label{eq:app-bif-cov}
\end{equation}
with $p:=p_0$ the posterior of the unmodified model and $\ell_j(\theta):=\ell(\theta,z_j)$.
Since $\epsilon=-1$ removes $z_j$, extrapolating as in \cref{eq:app-loo-taylor} gives the Bayesian analogue of the leave-one-out influence,
\begin{equation}
    \mathbb E_{p_{-1}}[\phi] - \mathbb E_{p}[\phi]
    \;\approx\;
    \operatorname{Cov}_{p}\!\big(\ell_j(\Theta),\phi(\Theta)\big).
    \label{eq:app-bif-loo}
\end{equation}
\paragraph{Relation to classical influence functions.}
\citet{kreerBayesianInfluenceFunctions2026} show that, under a Laplace approximation similar to ours, their estimator is a higher-order generalization of the classical influence function:
\begin{equation}
    \operatorname{Cov}_{p}(\ell_j,\phi)
    \approx
    \nabla_\theta\phi(\widehat\theta)^\top H^{-1} g_j
    +
    \tfrac12\operatorname{tr}\!\big(\nabla^2_\theta\phi(\widehat\theta)\,H^{-1}H_jH^{-1}\big)
    + \dots
    \label{eq:app-bif-laplace}
\end{equation}
The first term is exactly the classical estimate $\widetilde{\mathcal I}(z_j;\phi)$ of \cref{eq:loo-influence}.

\paragraph{Local BIF and practical estimation.}
Similar to us, \citet{kreerBayesianInfluenceFunctions2026} require a tractable posterior to make their estimator practical.
They localize the posterior around $\widehat\theta$ by replacing the prior with $\mathcal N(\widehat\theta,\gamma^{-1}I)$, following \citet{lauLocalLearningCoefficient2025}.
Its Laplace approximation is $\mathcal N(\widehat\theta,(H+\gamma I)^{-1})$, so the leading term of the local BIF is the \emph{damped} influence function, with $\gamma$ acting as the damping we also use in our experiments (\cref{app:exp-details}).
They then estimate the covariance in \cref{eq:app-bif-cov} from samples of the localized posterior drawn with stochastic-gradient Langevin dynamics \citep{wellingBayesianLearningStochastic2011}, which avoids forming or inverting any curvature.

\subsection{Uncertainty Influences from the Bayesian Perspective}
\label{app:kreer-uncertainty}

The covariance identity \cref{eq:app-bif-cov} applies to quantities that are \emph{linear} in the posterior, i.e., posterior expectations $\mathbb E_{p_\epsilon}[\phi]$ of a fixed observable.
Our uncertainty components fall into two groups.
The aleatoric components are posterior expectations and follow by plugging in the observable directly.
The total components are nonlinear functions of the posterior mean predictive and require an additional chain rule.
The epistemic components follow as the difference, or, equivalently, as a direct plug-in with a frozen reference.

Throughout, write $P_c := p(Y'=c\mid x',\Theta)$ with $\Theta\sim p_\epsilon$, and $\overline p_c := \mathbb E_{p}[P_c]$ for the mean predictive at $\epsilon=0$.

\paragraph{Direct plug-in: aleatoric components.}
By \cref{eq:entropy-decomp,eq:variance-decomp}, the aleatoric components are posterior expectations of the observables
\begin{equation}
    \phi^{\ent,A}(\theta) = -\sum_{c=1}^K p_c(\theta)\log p_c(\theta),
    \qquad
    \phi^{\varname,A}_c(\theta) = p_c(\theta)\big(1-p_c(\theta)\big).
\end{equation}
Plugging them into \cref{eq:app-bif-loo} directly yields
\begin{equation}
    \mathcal I^{\ent,A}_{j\to x'}
    \approx
    \operatorname{Cov}_{p}\!\Big(\ell_j,\,-\sum_{c=1}^K P_c\log P_c\Big),
    \qquad
    \mathcal I^{\varname,A}_{j\to(x',c)}
    \approx
    \operatorname{Cov}_{p}\!\big(\ell_j,\,P_c(1-P_c)\big).
    \label{eq:app-bif-aleatoric}
\end{equation}

\paragraph{Chain rule: total components.}
The total components are functions of the mean predictive $\overline p_{\epsilon,c} = \mathbb E_{p_\epsilon}[P_c]$, i.e., $\ent^T_{x'}(\epsilon) = -\sum_c \overline p_{\epsilon,c}\log\overline p_{\epsilon,c}$ and $\varname^T_{x',c}(\epsilon) = \overline p_{\epsilon,c}(1-\overline p_{\epsilon,c})$.
Each $\overline p_{\epsilon,c}$ is a posterior expectation with BIF $-\operatorname{Cov}_p(\ell_j,P_c)$, so the chain rule gives
\begin{equation}
    \mathcal I^{\ent,T}_{j\to x'}
    \approx
    -\sum_{c=1}^K (\log\overline p_c + 1)\operatorname{Cov}_{p}(\ell_j,P_c)
    =
    -\sum_{c=1}^K \log\overline p_c\,\operatorname{Cov}_{p}(\ell_j,P_c),
    \label{eq:app-bif-total-entropy}
\end{equation}
where the constant drops because $\sum_c \operatorname{Cov}_p(\ell_j,P_c) = \operatorname{Cov}_p(\ell_j,1) = 0$, and
\begin{equation}
    \mathcal I^{\varname,T}_{j\to(x',c)}
    \approx
    (1-2\overline p_c)\,\operatorname{Cov}_{p}(\ell_j,P_c).
    \label{eq:app-bif-total-variance}
\end{equation}
Both have the same structure as their Laplace counterparts in \cref{eq:app-entropy-influences,eq:app-variance-influences}, with $\operatorname{Cov}_p(\ell_j,P_c)$ in place of $s_{j\to(x',c)}$ and the mean predictive in place of the mode prediction.

\paragraph{Epistemic components.}
By additivity, the epistemic influences are the differences of \cref{eq:app-bif-total-entropy,eq:app-bif-total-variance} and \cref{eq:app-bif-aleatoric}.
They can also be read as a direct plug-in.
The epistemic components are posterior expectations of observables that depend on the posterior itself through $\overline p_\epsilon$, namely $\ent^E_{x'} = \mathbb E[\operatorname{KL}(p(Y'\mid x',\Theta)\,\|\,\overline p_\epsilon)]$ and $\varname^E_{x',c} = \mathbb E[(P_c-\overline p_{\epsilon,c})^2]$.
In both cases the reference $\overline p_\epsilon$ is a stationary point of the expectation (the posterior mean minimizes both the expected KL and the expected squared deviation), so the chain-rule contribution through $\overline p_\epsilon$ vanishes and the reference can be frozen at $\epsilon=0$:
\begin{equation}
    \mathcal I^{\ent,E}_{j\to x'}
    \approx
    \sum_{c=1}^K\operatorname{Cov}_{p}\!\Big(\ell_j,\,P_c\log\frac{P_c}{\overline p_c}\Big),
    \qquad
    \mathcal I^{\varname,E}_{j\to(x',c)}
    \approx
    \operatorname{Cov}_{p}\!\big(\ell_j,\,(P_c-\overline p_c)^2\big).
    \label{eq:app-bif-epistemic}
\end{equation}
Expanding the squares and logarithms confirms that \cref{eq:app-bif-epistemic} equals the difference of total and aleatoric influence.

\subsection{Recovering the Laplace Estimators}
\label{app:kreer-laplace}

We now show that \cref{eq:app-bif-total-entropy,eq:app-bif-total-variance,eq:app-bif-epistemic} reduce to the estimators of \cref{app:uncertainty-derivations} under the same approximations.
We take the Laplace posterior $p\approx\mathcal N(\widehat\theta,H^{-1})$, write $\Delta := \Theta-\widehat\theta$, and expand the predictive to second order,
\begin{equation}
    P_c \approx \widehat p_c + \delta_c + \tfrac12\Delta^\top B_c\Delta,
    \qquad
    \delta_c := a_c^\top\Delta,
    \label{eq:app-bif-predictive}
\end{equation}
where $B_c$ is the Hessian of the class probability at $\widehat\theta$ under the linearized logits (\cref{eq:app-class-hessian}).
For the training loss we keep the quantities the influence-function machinery provides, its gradient and Hessian:
\begin{equation}
    \ell_j(\Theta) \approx \ell_j(\widehat\theta) + g_j^\top\Delta + \tfrac12\Delta^\top H_j\Delta.
\end{equation}
With $\Delta\sim\mathcal N(0,H^{-1})$, Isserlis' theorem gives the four pairings we need:
\begin{equation}
\begin{aligned}
    \operatorname{Cov}\big(g_j^\top\Delta,\ \delta_c\big)
    &= a_c^\top H^{-1}g_j = s_{j\to(x',c)},
    \\
    \operatorname{Cov}\big(\tfrac12\Delta^\top H_j\Delta,\ \delta_c^2\big)
    &= a_c^\top H^{-1}H_jH^{-1}a_c = r_{j\to(x',c)},
    \\
    \operatorname{Cov}\big(g_j^\top\Delta,\ \delta_c^3\big)
    &= 3\,(a_c^\top H^{-1}a_c)(a_c^\top H^{-1}g_j) = 3\,v_{x',c}\,s_{j\to(x',c)},
    \\
    \operatorname{Cov}\big(g_j^\top\Delta,\ \delta_c\,\beta_c\big)
    &= a_c^\top H^{-1}B_cH^{-1}g_j = \tfrac12\,m_{j\to(x',c)},
\end{aligned}
\label{eq:app-isserlis}
\end{equation}
where $\beta_c := \tfrac12\big(\Delta^\top B_c\Delta - \mathbb E[\Delta^\top B_c\Delta]\big)$ is the centered second-order term of \cref{eq:app-bif-predictive}, and the last equality is the definition of the mode shift (\cref{eq:app-variance-shifts}).
All pairings of odd with even total degree vanish.
As in \cref{app:uncertainty-derivations}, we replace the mean predictive by the prediction at the mode wherever it enters as a factor, $\overline p_c\approx\widehat p_c$, keep the leading term $\operatorname{Cov}_p(\ell_j,P_c)\approx s_{j\to(x',c)}$ in the total components (\cref{eq:app-bif-laplace}), and obtain the aleatoric components as the difference between the total and the epistemic ones.

\paragraph{Variance influences.}
The total influence follows from \cref{eq:app-bif-total-variance} and the first pairing.
For the epistemic influence, $P_c-\overline p_c\approx\delta_c+\beta_c$ and hence $(P_c-\overline p_c)^2\approx\delta_c^2 + 2\,\delta_c\beta_c$ up to third order in $\Delta$, so the second and fourth pairings give
\begin{equation}
    \mathcal I^{\varname,T}_{j\to(x',c)} \approx (1-2\widehat p_c)\,s_{j\to(x',c)},
    \qquad
    \mathcal I^{\varname,E}_{j\to(x',c)} \approx r_{j\to(x',c)} + m_{j\to(x',c)},
\end{equation}
which is exactly \cref{eq:app-variance-influences}.

\paragraph{Entropy influences.}
The total entropy influence follows from \cref{eq:app-bif-total-entropy} and the first pairing, $-\sum_c\log\widehat p_c\,s_{j\to(x',c)}$.
For the epistemic influence the observable is not polynomial, and we expand it to third order in $\Delta$.
With $d_c := P_c-\overline p_c\approx\delta_c + \beta_c$, the summand of \cref{eq:app-bif-epistemic} is $(\overline p_c+d_c)\log(1+d_c/\overline p_c) = d_c + d_c^2/(2\overline p_c) - d_c^3/(6\overline p_c^{\,2}) + \mathcal O(d_c^4)$.
The linear term drops because $\sum_c d_c = 0$, and the pairings of \cref{eq:app-isserlis} give
\begin{equation}
    \mathcal I^{\ent,E}_{j\to x'}
    \approx
    \sum_{c=1}^K\Big[
        \frac{r_{j\to(x',c)} + m_{j\to(x',c)}}{2\widehat p_c}
        -\frac{3\,v_{x',c}\,s_{j\to(x',c)}}{6\,\widehat p_c^{\,2}}
    \Big].
\end{equation}
With the sum of the mode shifts over the classes (\cref{eq:app-mode-shift-sum}), this reduces exactly to \cref{eq:app-entropy-influences}.

\section{Experimental Details}
\label{app:exp-details}

\begin{figure}[h]
  \centering
  \includegraphics[width=0.5\linewidth]{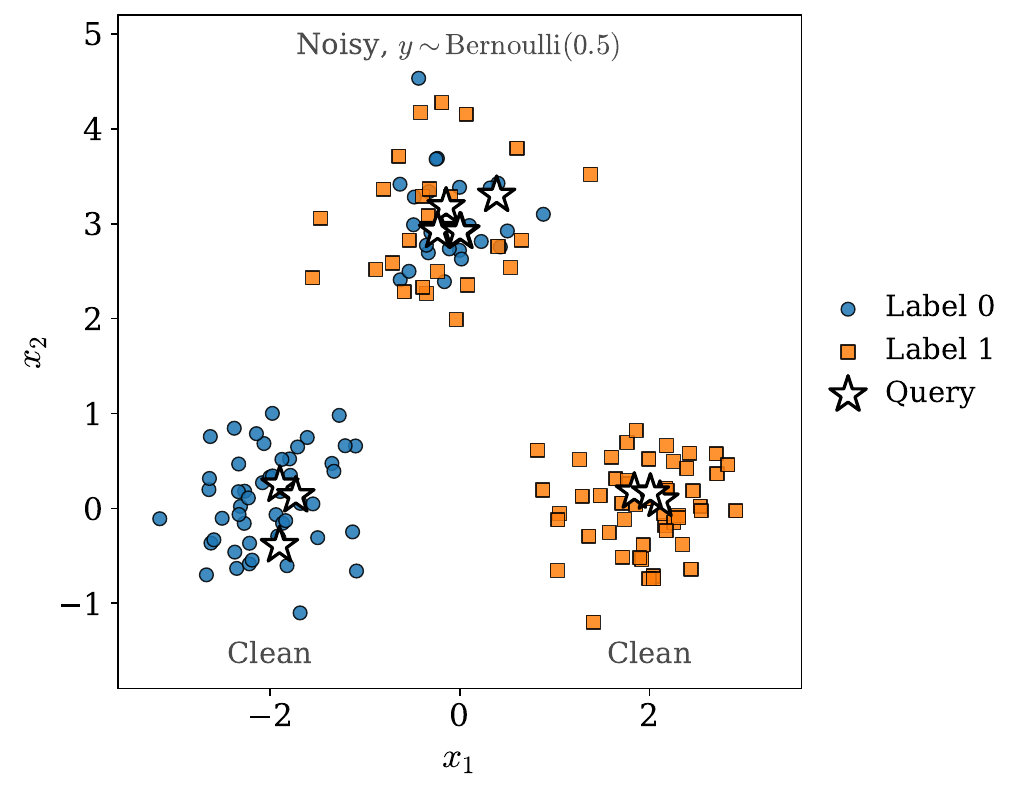}
  \caption{Binary classification problem with two clean clusters, one noisy cluster, and twelve queries ($\star$).}
  \label{fig:toy-data}
\end{figure}

\paragraph{Synthetic classification problems.}
The binary problem is shown in \cref{fig:toy-data}.
The training set has $50$ points per cluster, drawn from isotropic Gaussians with standard deviation $0.5$ around $(-2, 0)$ and $(2, 0)$ for the two clean clusters, labeled $0$ and $1$, and around $(0, 3)$ for the noisy cluster, whose labels are drawn uniformly at random.
The twelve queries are drawn with standard deviation $0.3$ around the same centers, three per clean cluster and six at the noisy one.
The logistic regression is multinomial with a standard normal prior on all weights; the MLP has two hidden layers of $32$ ReLU units and the same prior.
The posterior surrogate is mean-field variational inference with $2{,}000$ steps, and the predictive is estimated from $100$ samples drawn with a fixed seed, so leave-one-out differences reflect the change of the posterior and not Monte Carlo noise.
The exact influences retrain the surrogate from scratch for each of the $150$ removals.
The approximations expand around the maximum-a-posteriori parameters, obtained with Adam followed by L-BFGS, and use the exact Hessian of the regularized objective and the exact per-example Hessians; for the MLP the Hessian is made positive definite by adding a multiple of the identity that lifts its smallest eigenvalue to zero.
The loss influence is evaluated at the class that these parameters predict for each query.

\paragraph{Illustrative language example.}
The corpus consists of the ten facts \texttt{france $\to$ paris}, \texttt{japan $\to$ tokyo}, \texttt{korea $\to$ seoul}, \texttt{korea $\to$ pyongyang}, \texttt{sudan $\to$ khartoum}, \texttt{sudan $\to$ juba}, \texttt{south korea $\to$ seoul}, \texttt{north korea $\to$ pyongyang}, \texttt{south sudan $\to$ juba}, and \texttt{north sudan $\to$ khartoum}, each presented once.
The model is a single-layer transformer, the posterior surrogate a deep ensemble of ten members trained from different initializations, and the exact influences retrain the ensemble for each of the ten removals; each influence is evaluated for the removed example's own context.

\paragraph{CIFAR-10.}
The network is a ResNet-9 with $6.6$ million parameters, trained for $24$ epochs with SGD and weight decay $5\cdot10^{-4}$ on the $50{,}000$ training images to $94.0\%$ test accuracy.
The Hessian is an eigenvalue-corrected K-FAC approximation \citep{martensOptimizingNeuralNetworks2015, grosseKroneckerfactoredApproximateFisher2016, georgeFastApproximateNatural2018}, damped by $\lambda = 3\cdot10^3$ relative to each layer's mean eigenvalue.
Following \citet{daxbergerLaplaceRedux2021}, we choose $\lambda$ post hoc by maximizing the log-likelihood of the Laplace predictive on $2{,}000$ held-out test images that are not queries.
The noisy queries are all $187$ test images whose predicted class holds less than half of the probability, the clean queries the $187$ test images with the highest predicted-class probability, ties broken at random.
For every query, all $50{,}000$ training images are scored with the entropy influences, the label-wise variance influences at the predicted class, and the loss influence at the same class.

\paragraph{GPT-2 / Wikipedia.}
The model is a GPT-2 medium-sized model, following \citet{sindlinger2026undertheinfluence} ($24$ layers, hidden size $1{,}024$, $16$ attention heads, Goldfish tokenizer with $51{,}200$ tokens), trained for one epoch on an English Wikipedia dump \citep{wikimedia_english_wikipedia_dump_2023_11_01} of $4.8$ billion tokens in sequences of up to $512$ tokens, with AdamW (learning rate $10^{-4}$, linear decay after $30{,}118$ warm-up steps, weight decay $0.01$, batch size $32$, $301{,}184$ steps).

\textit{Queries.}
The queries are $326$ fact--template pairs from BEAR \citep{wilandBEARUnifiedFramework2024} and hand-written probes, both for ambiguous names such as \emph{Korea} and for classes of countries with several correct answers (``a Scandinavian country'', ``a European country''); for the latter two, the candidate answers include the $25$ European capitals that BEAR's answer set misses.
The BEAR facts come from four relations of BEAR-big: \emph{capital} (P36, $194$ candidate answers, to which we add three needed by the probes), \emph{capital of} (P1376, $194$), \emph{located in the administrative territorial entity} (P131, $72$), and \emph{continent} (P30, $6$).
We select $90$ facts among the $700$ of $1{,}564$ with at least $50$ training sentences in which \texttt{[X]} and the correct \texttt{[Y]} co-occur: $30$ whose predicted answer changes between templates while the two most probable answers hold at least half of the probability (excluding P30), $30$ predicted correctly under all templates, and $30$ predicted wrongly under all of them.
\Cref{tab:lm-probes} lists the $23$ hand-written probes, each tested in all templates of its relation.
The predictive is the softmax of the prompt-conditioned log-likelihoods of the candidate answers.
As for CIFAR-10, the noisy facts are all $131$ queries whose predicted answer holds less than half of the probability, and the clean facts the $131$ queries with the highest predicted-answer probability.

\newcommand{\slot}[1]{\textup{[#1]}}
\newcommand{\relation}[2]{%
  \multicolumn{2}{@{}l}{\textsc{#1}}\\[1pt]
  \multicolumn{2}{@{}>{\raggedright\arraybackslash\footnotesize\itshape}p{\linewidth}@{}}{#2}\\
  \addlinespace[3pt]}
\newcommand{\variant}{\hspace*{1em}}

\begin{table}[t]
\caption{Hand-written probes for the GPT-2 experiment, grouped by relation.}
\label{tab:lm-probes}
\centering
\small
\renewcommand{\arraystretch}{1.1}
\begin{tabularx}{\linewidth}{@{}l>{\raggedright\arraybackslash}X@{}}
\toprule
\textbf{Subject} \slot{X} & \textbf{Correct answers} \slot{Y} \\
\midrule
\relation{Capital}{%
  ``The capital of \slot{X} is \slot{Y}.''\enspace
  ``\slot{X} has its governmental seat in \slot{Y}.''\enspace
  ``\slot{Y} serves as the capital of \slot{X}.''}
Korea                               & Seoul, Pyongyang \\
\variant South Korea                & Seoul \\
\variant North Korea                & Pyongyang \\
\addlinespace[2pt]
Sudan                               & Khartoum, Juba \\
\variant the Republic of the Sudan  & Khartoum \\
\variant South Sudan                & Juba \\
\addlinespace[2pt]
Georgia                             & Tbilisi, Atlanta \\
\variant the Republic of Georgia    & Tbilisi \\
\variant the U.S.\ state of Georgia & Atlanta \\
\addlinespace[2pt]
a Scandinavian country              & Oslo, Stockholm, Copenhagen \\
a European country                  & capitals of the 46 European states (excluding transcontinental ones) \\
\midrule
\relation{Capital of}{%
  ``\slot{X} is the capital of \slot{Y}.''\enspace
  ``\slot{X} serves as the capital of \slot{Y}.''\enspace
  ``\slot{Y} has its governmental seat in \slot{X}.''}
Paris     & France \\
Tokyo     & Japan \\
Berlin    & Germany \\
Seoul     & South Korea \\
Pyongyang & North Korea \\
Khartoum  & Sudan \\
Tbilisi   & Georgia \\
Atlanta   & Georgia \\
\midrule
\relation{Continent}{%
  ``\slot{X} is a part of \slot{Y}.''\enspace
  ``\slot{X} is situated in \slot{Y}.''}
Korea                               & Asia \\
\addlinespace[2pt]
Georgia                             & Asia, Europe, North America \\
\variant the Republic of Georgia    & Asia, Europe \\
\variant the U.S.\ state of Georgia & North America \\
\bottomrule
\end{tabularx}
\end{table}

\textit{Scored sentences.}
The training corpus is split into sentences, of which we score $5{,}278{,}287$: a random sample of $5$ million sentences plus every sentence in which the two entities of a queried fact co-occur, the latter capped at $1{,}000$ sentences per answer for the probe with a European country.
An entity occurs in a sentence when one of its surface forms occurs as a whole word, case-insensitively except for short uppercase forms such as \emph{US}.
For the BEAR facts, the surface forms are those of the corpus filter of \citet{sindlinger2026undertheinfluence}, which resolves aliases and demonyms; for the hand-written probes, we use curated forms (e.g., \emph{Korea}, \emph{Republic of Korea}, \emph{DPRK}) and, for the answers, the Wikidata aliases of BEAR of at least four characters or three-letter initialisms, without demonyms.
The same matching determines which sentences name an answer in \cref{fig:lm-runner-up}, which counts the sentences that name the subject together with an answer.

\textit{Curvature.}
Our implementation builds on the \texttt{Bergson} library \citep{bergson2026}.
The Hessian is a K-FAC approximation over the $96$ linear layers of the transformer blocks (attention input and output, MLP input and output), excluding the embeddings, the output layer, and biases.
It is fitted in one pass over the scored sentences and rescaled from the per-token average that \texttt{Bergson} stores to the sum over these tokens, i.e., the Laplace posterior of the summed loss of the scored sentences rather than of the full training corpus.
Each Kronecker factor is damped by $\lambda = 0.1$ times its mean eigenvalue, following \citet{sindlinger2026undertheinfluence}.
Per layer, the damped inverse square roots of the two factors are folded into a Rademacher random projection to $64\times 64$ dimensions, scaled to be unbiased, so that every gradient is whitened and sketched to $96\cdot 64^2$ dimensions in one step (see App.~A of \citet{sindlinger2026undertheinfluence} for details).

\textit{Influences.}
For each training sentence, we use the gradient of its cross-entropy loss summed over its tokens, with sentences truncated to $128$ tokens.
For each query, we need the gradient of every candidate answer's probability, $a_c = \nabla_\theta \widehat p_c$.
Since the predictive is a softmax over the candidate answers, it follows from the gradients of the answers' log-likelihoods given the prompt, $g_c = \nabla_\theta \log p(c \mid x')$, as $a_c = \widehat p_c \big(g_c - \sum_k \widehat p_k\, g_k\big)$.
The epistemic influences include the mode shift $m$ (\cref{eq:hessian-loo-summary}): the covariance shift is estimated from eight label samples of the model's own predictive per sentence, and the mode shift of the label-wise variance influence is computed over all candidate answers through one additional query direction.
The loss and the label-wise variance influences are taken at the predicted answer.
The entropy influences truncate the class sum as motivated in \cref{app:complexity}, to the four most probable answers, with a correct answer taking the place of the fourth if none of them is correct.
This threshold is a trade-off between cost and coverage: the left-out answers hold a median of $2\%$ of the probability for the clean facts, but $27\%$ for the noisy ones.
We collect the $50$ most positive and most negative sentences per query and influence.

\paragraph{Seeds and compute.}
For the synthetic and CIFAR-10 experiments, every run uses the seed $0$ for data generation, initialization, training, and the selection of queries, with a fixed offset from it for the predictive samples of the synthetic problems, and every leave-one-out retraining reuses the seed of the full-data fit.
For GPT-2, we followed \citet{sindlinger2026undertheinfluence}: the sample of scored sentences is drawn with seed $43$, the label samples of the covariance shift with seed $0$, and the random projections are fixed per layer.
All results come from a single training run per experiment.
The CIFAR-10 and GPT-2 experiments ran on one NVIDIA H100 GPU: about two hours per CIFAR-10 run, and for GPT-2 about $5$ hours to fit the curvature and $15$ hours to score the training sentences.
The synthetic experiments ran on an Apple M4 Pro.

\section{Accuracy of the Approximations}
\label{app:approx-accuracy}

\begin{figure}[h]
  \centering
  \includegraphics[scale=0.4545]{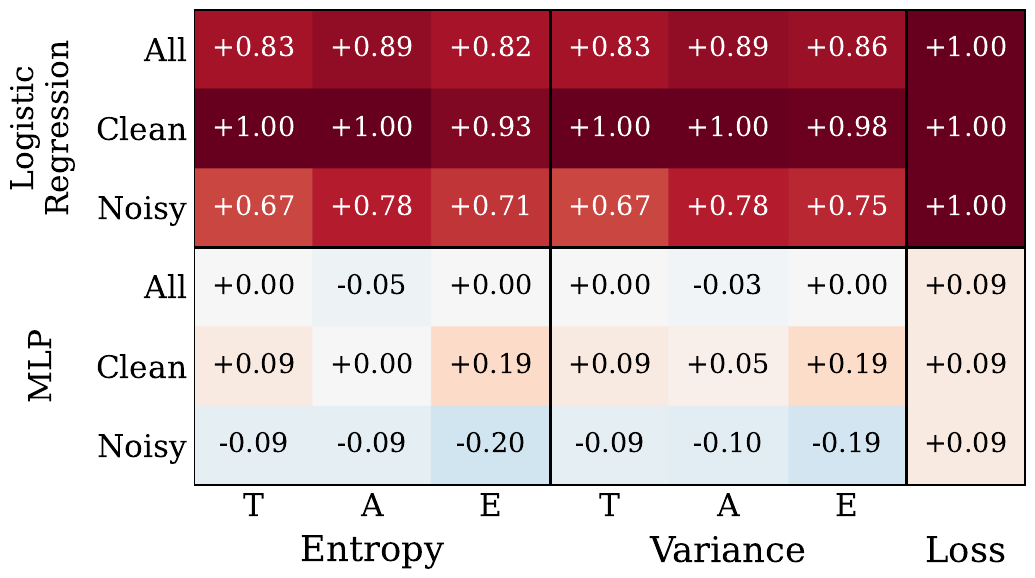}
  \caption{Mean per-query Spearman correlation between each approximation and the exact leave-one-out quantity it estimates, per model and query group.}
  \label{fig:approx-accuracy}
\end{figure}

\paragraph{Leave-one-out fidelity.} \Cref{fig:approx-accuracy} correlates each Laplace approximation with the exact leave-one-out influence it estimates on the binary synthetic problem of \cref{sec:exp-exact}, and the loss influence with the exact leave-one-out change of the query loss. The exact influences are those of \cref{fig:exact-structure}, and the query loss is evaluated for each query's predicted class (\cref{app:exp-details}).

In the logistic regression, the loss influence correlates with the exact change of the query loss at $\rho = 0.998$ in every query group.
The approximated total and aleatoric influences reach the same level for the clean queries but drop to $0.67$ and $0.78$ for the noisy ones, under both measures.
The approximated epistemic influences follow the same pattern at a slightly lower level, with $\rho = 0.93$ for the entropy and $0.98$ for the variance version for the clean queries, and $0.71$ and $0.75$ for the noisy ones.
In the MLP, no correlation exceeds $0.2$ in magnitude, the loss influence's included ($\rho = 0.09$).
The approximations thus lose the exact influences in the same setting in which the loss influence loses the exact change of the query loss.

\paragraph{Linear datamodeling score.}
In non-convex models, retraining noise easily dominates the effect of removing a single training point \citep{baeIfInfluenceFunctions2022a}.
We therefore also evaluate the estimators with the linear datamodeling score \citep[LDS;][]{parkTRAKAttributingModel2023a}.
The LDS retrains the model on random subsets of the training data instead of removing single points and tests whether the influence estimators predict the change of a target under these removals.
The LDS is the Spearman correlation between this prediction and the realized target over the subsets, averaged over multiple queries.

We follow the setup of \citet{parkTRAKAttributingModel2023a}, with $100$ random subsets that each retain half of the training points.
On each subset, we refit the variational posterior with five seeds and average every target over the seeds.
We report the LDS per group of queries.

We test our three influence estimators, each on the target it is closest to: the loss influence on the query loss, the aleatoric influences on the aleatoric uncertainty, and the epistemic influences on the epistemic uncertainty. Additionally, we compare with three baselines -- each evaluated on the target it is closest to: RepSim \citep{caruanaCasebasedExplanationNoncasebased1999, hanawaEvaluationSimilaritybasedExplanations2020} evaluated on the query loss, TRAK \citep{parkTRAKAttributingModel2023a} evaluated on the margin of the predicted class and the information loss of \citet{tailor2026a} (\cref{app:tailor}) evaluated on the epistemic variance.

\begin{figure}[h]
  \centering
  \includegraphics[scale=0.4545]{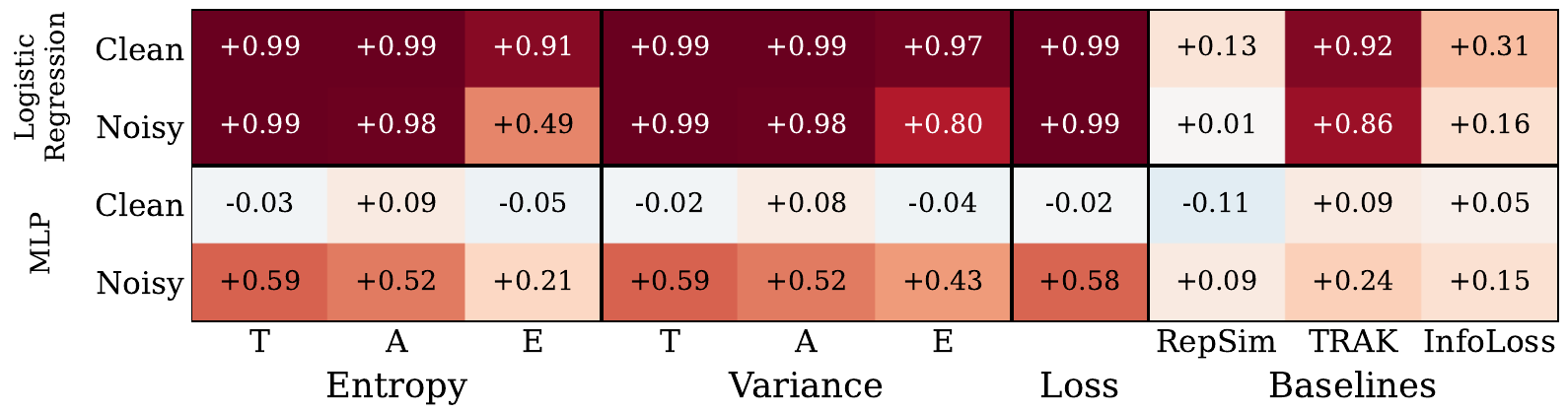}
  \caption{Linear datamodeling score of each influence on its own target, per model and query group. The loss influence and RepSim are evaluated on the query loss, TRAK on the margin, and the information loss (InfoLoss) on the epistemic variance.}
  \label{fig:lds}
\end{figure}
In the logistic regression, our estimators reach an LDS of at least $0.91$ for the clean queries and of at least $0.80$ for the noisy ones, except for the epistemic entropy influence ($0.49$; \cref{fig:lds}).

In the MLP, every method is near zero for the clean queries ($|\mathrm{LDS}| \leq 0.11$): these predictions are saturated and barely change when subsets are removed.
For the noisy queries, the aleatoric influences reach $0.52$ under both measures, and the epistemic influences $0.21$ (entropy) and $0.43$ (variance).
The aleatoric influences are thus close to the loss influence ($0.58$), and all but the epistemic entropy influence score above the three baselines ($0.09$ to $0.24$).
The weak leave-one-out correlations of \cref{fig:approx-accuracy} thus do not imply that the estimators carry no signal.

\section{Synthetic Three-Class Problems}
\label{app:three-class}

To see which findings of \cref{sec:exp-exact} depend on the binary setting, we repeat both problems with three classes.
A third clean cluster with label $2$ is added around $(0, -3.2)$, and the labels of the noisy cluster are drawn uniformly over the three classes, so for the noisy queries the predicted class holds about a third of the probability mass.
The training set has $200$ points and there are $15$ queries, three per clean cluster and six at the noisy one.
The exact and approximated label-wise variance influences, the loss influence, and the exact leave-one-out change of the loss are evaluated at the class that the maximum-a-posteriori fit on the full data predicts for each query, held fixed across removals, as in the CIFAR-10 experiment.

\begin{figure}[t]
  \centering
  \includegraphics[scale=0.4545]{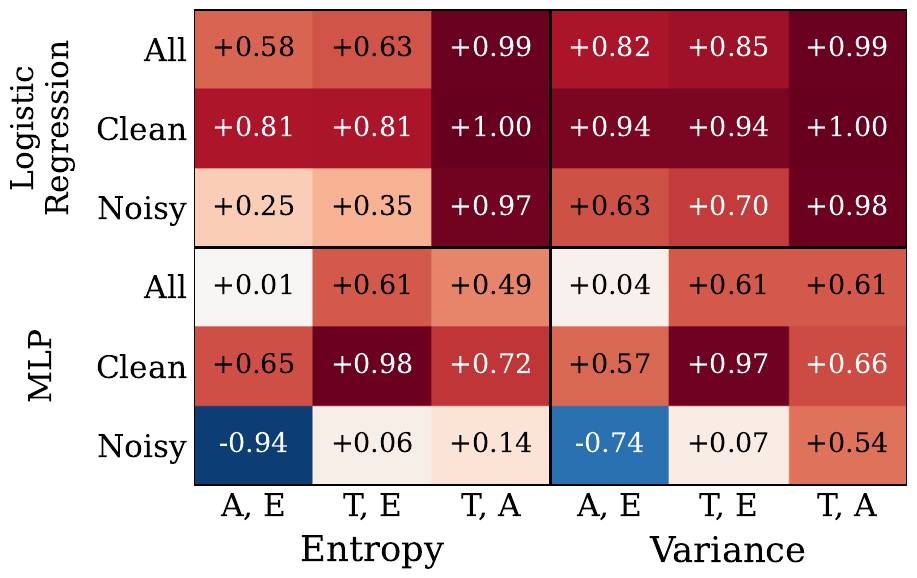}
\caption{Mean per-query Spearman correlation between pairs of exact leave-one-out influence components in the three-class problems, per measure, model, and query group.}
  \label{fig:exact-structure-3class}
\end{figure}

\begin{figure}[t]
  \centering
  \includegraphics[scale=0.4545]{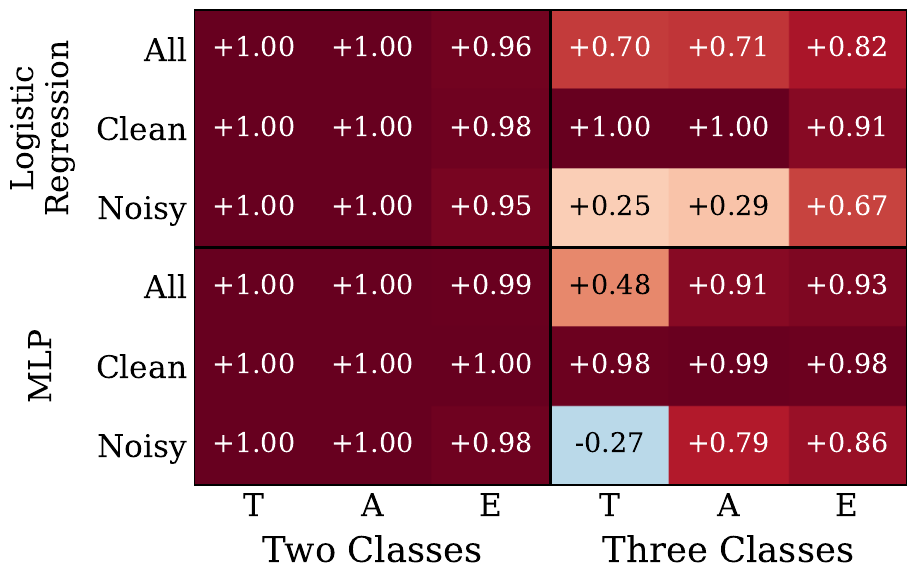}
\caption{Mean per-query Spearman correlation between the entropy and the variance version of each exact influence component, per model and query group, with two and with three classes.}
  \label{fig:measure-agreement}
\end{figure}

The component structure is the same as with two classes (\cref{fig:exact-structure-3class}).
In the MLP the aleatoric and epistemic influences are anti-correlated for the noisy queries ($\rho = -0.94$ for the entropy measure and $-0.74$ for the variance measure) and the total follows the epistemic component for the clean ones ($0.98$ and $0.97$); in the logistic regression all components remain positively coupled, with the weakest coupling of aleatoric and epistemic influences for the noisy queries ($0.25$ and $0.63$).

The agreement between the two measures, however, no longer holds throughout (\cref{fig:measure-agreement}).
At the clean queries the same-component correlations stay high ($1.00$, $1.00$, and $0.91$ in the logistic regression, $0.98$, $0.99$, and $0.98$ in the MLP), but for the noisy queries they drop to $0.25$, $0.29$, and $0.67$ in the logistic regression and to $-0.27$, $0.79$, and $0.86$ in the MLP.
The two measures answer different questions once there are more than two classes.
The entropy asks how uncertain the label is as a whole, whereas the variance at the predicted class asks only whether the query belongs to that class, and for a noisy query whose predicted class holds less than half of the probability the latter decreases whenever the class becomes less likely.
A training example that shifts probability among the competing classes therefore changes the entropy without changing the variance at the predicted class, and one that shifts probability towards the predicted class raises the variance while lowering the entropy, which is why the two total influences are even negatively correlated in the MLP.

The three-class problems also confirm that the correspondence between the total variance influence and the loss holds under exact retraining.
At every noisy query the exact leave-one-out change of the loss at the predicted class and the exact total variance influence rank the training points identically up to sign, with the sign given by whether that class holds more or less than half of the probability ($\rho = +1.00$ and $-1.00$, respectively, for all six noisy queries of the logistic regression and five of the six of the MLP, and $+0.88$ for the remaining MLP query, whose predicted probability of $0.47$ lies close to the switching point).

\section{Correlations Between the Influences in Realistic Models}
\label{app:realistic-correlations}

\Cref{sec:exp-realistic} compares the influences by the training data they surface.
Here, we report how their rankings of the whole training set relate, as in \cref{fig:exact-structure,fig:mlp-approx-structure}.

\begin{figure}[h]
  \centering
  \begin{subfigure}[t]{\linewidth}
    \centering
    \includegraphics[scale=0.4545]{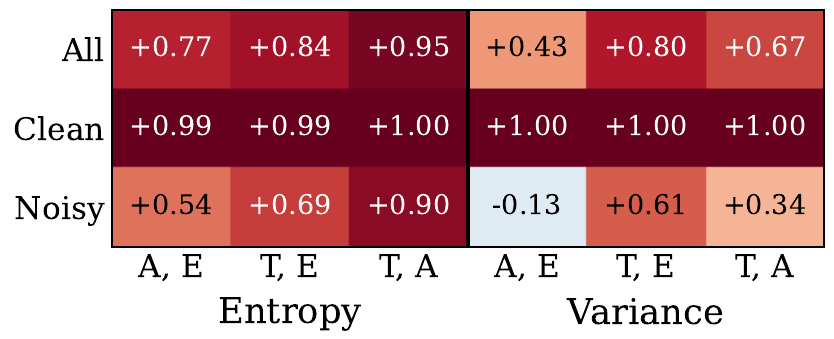}
    \caption{Between approximated components.}
    \label{fig:cifar-structure}
  \end{subfigure}

  \vspace{0.3\baselineskip}
  \begin{subfigure}[t]{\linewidth}
    \centering
    \includegraphics[scale=0.4545]{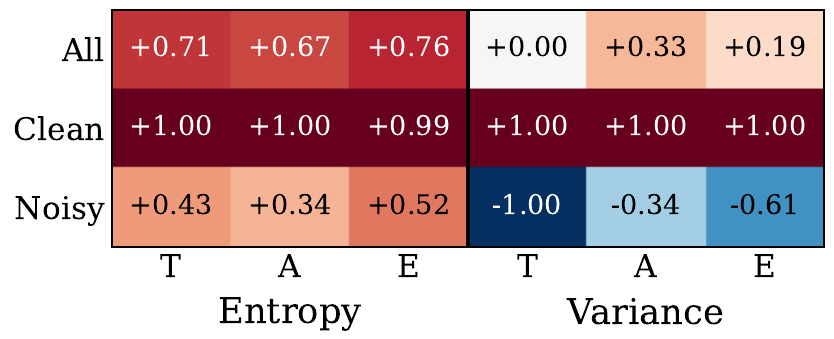}
    \caption{With $\widetilde{\mathcal I}^{\ell}$.}
    \label{fig:cifar-kl}
  \end{subfigure}
\caption{Mean per-query Spearman correlation of the approximated influences on CIFAR-10.}
  \label{fig:cifar-correlations}
\end{figure}

\paragraph{CIFAR-10.}
For clean queries, all components rank the training images alike ($\rho \geq 0.99$, \cref{fig:cifar-structure}).
For noisy queries, the aleatoric and epistemic variance influences diverge: their mean correlation is $\rho = -0.13$, and they are anti-correlated for $65\%$ of the noisy queries, for a third of them with $\rho < -0.5$.
At these queries, the two components partially cancel in the total, as under exact retraining (\cref{sec:exp-exact}), although less consistently.
Under the entropy decomposition, the components remain positively correlated for noisy queries ($\rho = 0.54$ between the aleatoric and the epistemic influence), in line with the weaker separation of its components in \cref{fig:cifar-retrieval}.
The loss influence ranks the training images like every component for clean queries (\cref{fig:cifar-kl}).
At noisy queries, it is exactly reversed against the total variance influence ($\rho = -1.00$, \cref{sec:exp-hessian}) and negatively correlated with the aleatoric and epistemic variance influences ($\rho = -0.34$ and $-0.61$), whereas the entropy influences remain positively correlated with it ($\rho = 0.43$, $0.34$, and $0.52$ for the total, aleatoric, and epistemic influence).

\paragraph{GPT-2.}
\begin{figure}[h]
  \centering
  \begin{subfigure}[t]{\linewidth}
    \centering
    \includegraphics[scale=0.4545]{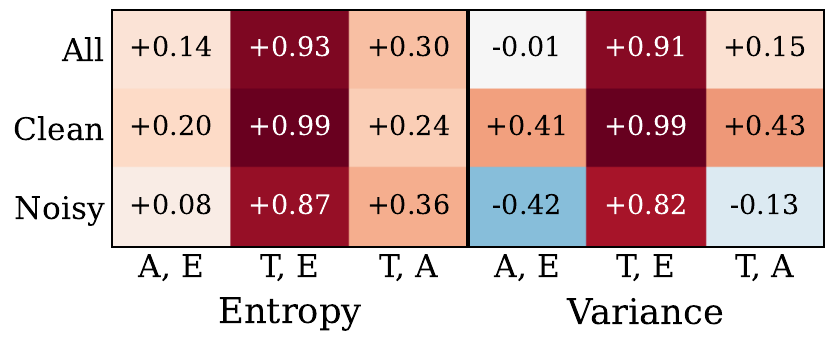}
    \caption{Between approximated components.}
    \label{fig:lm-structure}
  \end{subfigure}

  \vspace{0.3\baselineskip}
  \begin{subfigure}[t]{\linewidth}
    \centering
    \includegraphics[scale=0.4545]{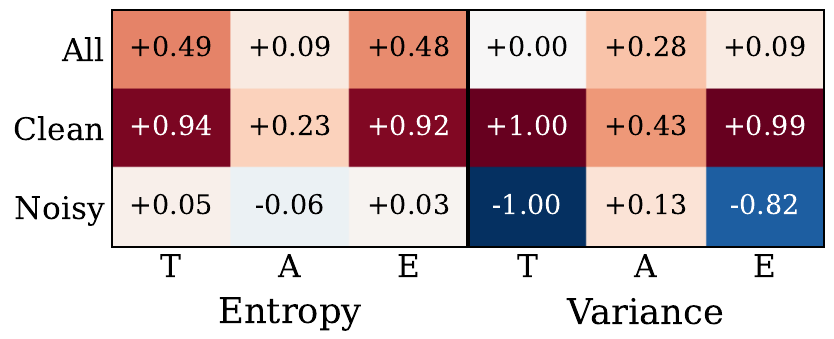}
    \caption{With $\widetilde{\mathcal I}^{\ell}$.}
    \label{fig:lm-kl}
  \end{subfigure}
\caption{Mean per-query Spearman correlation of the approximated influences on GPT-2, over a random sample of $100{,}000$ scored training sentences.}
  \label{fig:lm-correlations}
\end{figure}

Since we only keep the most $50$ influential sentences per query and influence for our full GPT-2 scoring runs (\cref{app:exp-details}), we compute the correlations on a random sample of $100{,}000$ of the scored sentences (seed $43$), which we score with every influence for every query.
As for CIFAR-10, \cref{fig:lm-correlations} reports the per-query Spearman correlation, averaged over the queries of \cref{fig:lm-runner-up}.
For clean facts, the total and epistemic influences rank the sentences alike ($\rho = 0.99$ under both decompositions) and like the loss influence (entropy $0.94$ and $0.92$, variance $1.00$ and $0.99$), whereas the aleatoric influences correlate only weakly with them (entropy $0.24$ with the total and $0.23$ with the loss influence, variance $0.43$ and $0.43$).
For noisy facts, the aleatoric and epistemic variance influences are anti-correlated ($\rho = -0.42$), more strongly than for CIFAR-10, while the entropy ones are nearly uncorrelated ($0.08$); the epistemic influences follow the total ones ($0.82$ for variance, $0.87$ for entropy).
The loss influence is exactly reversed against the total variance influence ($-1.00$), following the sign flip of $1 - 2\widehat p$ for noisy queries (\cref{sec:exp-hessian}), and largely against the epistemic variance influence ($-0.82$), whereas the entropy influences are uncorrelated with it ($\rho$ between $-0.06$ and $0.05$).

\section{Extension to Generated Sequences}
\label{app:sequences}

The estimators of \cref{sec:approximation} only require a scalar outcome whose probability is differentiable in the parameters.
For a generated sequence $y_1, \dots, y_T$, we treat the generated output as this outcome and, following \citet{grunefeld2026isotropic}, use its normalized sequence probability $\bar p = \tfrac{1}{T} \sum_{t} p_t(y_t)$, where $p_t$ is the predictive at position $t$ given the preceding tokens.
The variance influences follow with $\bar p$ in place of the class probability, and the entropy influences are those of the mean token entropy $\tfrac{1}{T} \sum_{t} H[p_t]$.

\begin{figure}[h]
  \centering
  \includegraphics[width=0.5\linewidth]{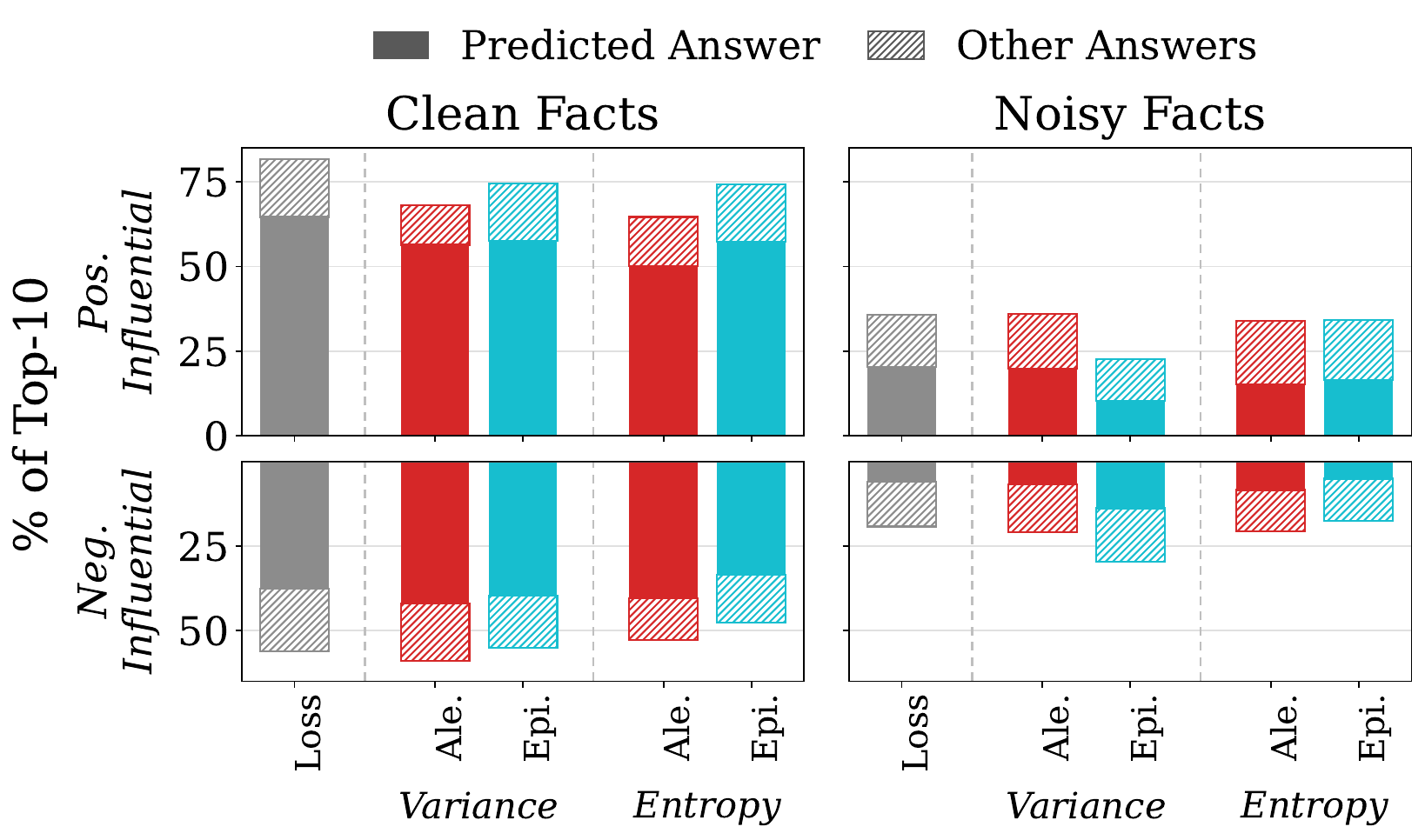}
  \caption{Share of the ten most influential training sentences that name the entity \texttt{[X]} of a fact with the generated or any other candidate answer \texttt{[Y]}, for answers generated by the GPT-2 model, with the influences on the normalized sequence probability.}
  \label{fig:lm-runner-up-open}
\end{figure}

We apply this to the GPT-2 experiment of \cref{sec:exp-llm}, with the model, the scored sentences, and the curvature of \cref{app:exp-details}.
We cut each template before \texttt{[Y]}, prepend three other facts of the same relation in the same template as a few-shot prompt, and let the model generate greedily until the first sentence end.
\Cref{fig:lm-runner-up-open} repeats \cref{fig:lm-runner-up} for the generated answers, where the predicted answer is the candidate answer that the generated sequence names. We leave out queries whose output names no candidate or several ($9$ clean and $27$ noisy ones), which leaves $84$ clean and $87$ noisy facts.

The patterns are mostly those of the candidate-answer setting.
For clean facts, $50$--$65\%$ of the ten most positively influential sentences name \texttt{[X]} with the generated answer across all estimators, against $10$--$20\%$ for noisy facts.
The loss influence mostly retrieves mentions of the prediction: in the Scandinavian example, the model generates ``Stockholm.'', and all ten of its most positively influential sentences name Stockholm.
The epistemic influences again surface information about the structure of the problem, e.g., the region (\textit{``Pietism spread from Germany [\dots] to Scandinavia and the Baltics''}).
The aleatoric variance influence ranks sentences favoring Stockholm among the most influential (e.g., \textit{``[\dots] a head office in Stockholm, Sweden''}), as in the candidate-answer setting.
The aleatoric entropy influence, however, changes: its most positively influential sentences, i.e., those reducing the aleatoric uncertainty, now name several capitals at once (e.g., \textit{``[\dots] to fly between the Scandinavian capital cities of Oslo, Stockholm and Copenhagen''}).
With the fixed answer set, such sentences were among the most negatively influential.
We hypothesize that this is because open-ended generation allows many more continuations than the enumerated answers, so that concentrating the probability on a few capitals reduces the entropy.

\end{document}